# ChemRad-OCSR: A Vision-Language Foundation Model Approach for Radiochemical Structure Recognition

Dutao Zhang[1], Tiantao Liu[1], Xinke Zhan[1], Tian Liao[1], Jiahui Xu[1], Kuangyu Shi[2], Shirley W. I. Siu[1],*

[1] Centre for Artificial Intelligence Driven Drug Discovery, Faculty of Applied Sciences, Macao Polytechnic University, Macao, China

[2] Department of Nuclear Medicine, Bern University Hospital, University Hospital Bern, Bern, Switzerland

*Corresponding author: Shirley W. I. Siu

Email: shirleysiu@mpu.edu.mo

## Abstract

Optical chemical structure recognition converts molecular drawings into machine-readable structures. In radiochemical drawings, omitting an isotope label or misreading a metal-containing structure can change the identity of the molecule. We developed ChemRad-OCSR by adapting a vision–language model to generate SMILES strings from molecular images. Training combined replay of general and radiochemistry-related examples with reference-guided penalties on structural symbols. ChemRad-OCSR achieved canonical exact-match accuracies of 58.95% on 95 radiochemical images, 83.00% on 100 chelator drawings and 67.85% on a combined set of 3704 unique structures, outperforming the external models on all three comparisons. It also achieved the highest accuracy on three of ten general benchmarks. On the 300-sample subset with SMILES longer than 100 characters, exact-match accuracy fell to 6.67%. In a multi-turn evaluation, automatic routing yielded 59.50% exact-match accuracy on 200 molecular images, compared with 61.00% when the recognition route was specified.

### Scientific Contribution

In this work, we made the following contributions:

1. *ChemRad-OCSR for radiochemistry-related structure recognition.* We developed ChemRad-OCSR, a multimodal large language model that achieves strong performance on radiochemistry-related structure recognition and competitive results on general OCSR benchmarks.

2. *Comprehensive benchmarking and structural error analysis.* We assembled a traceable evaluation suite covering general, radiochemistry-related, and long-sequence structures, with checks for training–test molecular overlap and cross-dataset duplicates. Complementary metrics and structural stratification characterize whole-structure accuracy, local structural errors, and the preservation of key chemical attributes.

3. *A radiochemistry-aware structure adaptation framework to mitigate forgetting during domain adaptation.* The framework combines joint data replay with reference SMILES-guided negative supervision. Reference SMILES are used to identify structurally valid symbols, while negative supervision suppresses the generation of symbols unsupported by the reference structure. Penalty strengths are adaptively adjusted based on prediction-error feedback, enabling more effective domain adaptation.

4. *Task-switchable structure recognition and general dialogue.* We developed a shared-backbone framework that integrates radiochemistry-related structure recognition and general dialogue within a unified conversational system. LoRA decouples specialist parameter updates from the frozen backbone, enabling dynamic adapter activation for different tasks. Using aLoRA, the framework retains dialogue context and reuses the adapter-independent prefix KV cache to reduce redundant context computation.

# 1 Introduction

## 1.1 Background

OCSR converts two-dimensional chemical structure images in papers, patents, and databases into machine-readable SMILES, providing a foundation for chemical literature digitization, drug knowledge extraction, and molecular database construction. The task requires handling isotopic labels, metal centers, chelators, stereochemistry, diverse bond types, formal charges, complex connectivity, and disconnected components. In some radiopharmaceuticals, these features may occur together with chelating structures, linkers, and targeting moieties [14,15]. Although these have explicit representations in SMILES, they can appear in diverse visual forms in molecular structure images, making them challenging to recognize accurately. Early

OCSR systems relied primarily on image processing rules, character recognition, and heuristic structure reconstruction. With advances in deep learning, existing methods have been developed along two main technical routes. The first aims to generate molecular sequences. DECIMER uses image-to-SMILES modeling, whereas Img2Mol first predicts a Continuous and Data-Driven Descriptors (CDDD) from an image and then generates SMILES using a pretrained decoder [1,2,35]. These methods ultimately output SMILES without explicitly returning atom coordinates or bond graphs at the inference interface. Consequently, accurate structure recognition relies on effective integration of visual feature extraction and sequence decoding. Alternative methods recover atoms, bonds, coordinates, or molecular graphs, as exemplified by MolScribe, MolGrapher, and MolNexTR [3–5]. These methods explicitly predict the two-dimensional locations of atoms in the image, as well as bond types and connectivity that are represented in SMILES [3–5]. However, explicitly predicting these structural components introduces additional prediction tasks and requires training data with corresponding atom, bond, and spatial annotations. Jointly optimizing these prediction tasks may also require careful balancing of multiple training objectives. Recently, OCSR has expanded from dedicated visual recognition models to methods based on VLM. Rather than building a visual encoder and decoder specifically for molecular recognition, these methods combine visual encoding with a VLM and fine-tuning that builds on the pretrained knowledge of large language models to use domain fine-tuning to convert molecular structure images into SMILES. ChemVLM combines pretrained visual and chemical language models for chemical image understanding, while GTR-CoT fine-tunes a VLM using graph-traversal chains of thought to generate atom–bond relationships before producing SMILES [36]. Beyond SMILES prediction, LLM-based systems can also use their language capabilities to support dialogue and textual explanations of recognized structures.

## 1.2 Related Work

Existing OCSR methods recover chemical structures mainly through molecular sequence generation or explicit graph parsing. DECIMER combines visual encoding with Transformer decoding to convert structure images into molecular sequences [1], whereas Img2Mol predicts continuous molecular representations and then recovers SMILES with a pretrained decoder [2]. MolScribe, MolGrapher, and MolNexTR reconstruct molecular graphs by predicting atoms, bonds, and geometric information [3–5]. These different recovery approaches collectively provide the technical basis for extracting machine-readable structures from molecular images.

For abbreviations and extended structural expressions in literature, MolParser uses E-SMILES and trains on synthetic and real images [6]. Pretrained multimodal models further extend OCSR modeling: ChemVLM incorporates chemical image recognition and molecular understanding into a unified vision-language model [8]; GTR-CoT assists structure recovery through graph-traversal-based atom and bond prediction [7]; and MolSight combines SMILES pretraining, multigranularity supervision, and reinforcement learning to investigate stereochemical recognition [9]. These studies improve OCSR through structural representations, pretrained foundations, and supervision.

# 2 Methods

## 2.1 Task Definition

Given a two-dimensional molecular structure image $I$, the model generates a SMILES sequence $Y = (y_1, \ldots, y_T)$, where $y_t$ denotes the $t$-th output token and $T$ is the sequence length. The model autoregressively defines the conditional sequence probability as:

$$p_\theta(Y \mid I) = \prod_{t=1}^{T} p_\theta(y_t \mid I, y_{<t})$$

where $\theta$ denotes the trainable model parameters and $y_{<t}$ is the token prefix preceding position $t$. Supervised training uses teacher forcing to predict each reference token from the input image and the reference sequence prefix. The cross-entropy loss is defined as:

$$\mathcal{L}_{\mathrm{CE}} = -\frac{1}{T} \sum_{t=1}^{T} \log p_\theta(y_t \mid I, y_{<t})$$

To discourage the generation of SMILES structural symbols unsupported by the reference structure, we introduce a label-conditioned penalty - radiochemistry-guided symbolic penalty (RGSP). Let $C_k$ denote the set of vocabulary tokens associated with the $k$-th category of SMILES structural symbols. The summed probability of tokens in this category at position $t$ is defined as:

$$q_{t,k} = \sum_{v \in C_{\mathrm{k}}} p_\theta(v \mid I, y_{<t})$$

The reference SMILES determines whether each category is subject to negative supervision. Specifically, $a_k(Y) = 1$ when the corresponding structural property is absent from the reference structure, and $a_k(Y) = 0$ otherwise. The RGSP loss takes an unlikelihood form:

$$\mathcal{L}_{\mathrm{RGSP}} = -\sum_{k=1}^{K} w_k a_k(Y) \frac{1}{T} \sum_{t=1}^{T} \log(1 - q_{t,k})$$

where $K$ is the number of symbol categories and $w_k$ is the label-conditioned penalty penalty weight configured using prediction-error feedback. When the reference structure contains a particular property, its category-specific penalty is inactive, and the corresponding tokens remain supervised by cross-entropy.Therefore, the joint training objective is:

$$\mathcal{L}_{\mathrm{total}} = \mathcal{L}_{\mathrm{CE}} + \mathcal{L}_{\mathrm{RGSP}}$$

Cross-entropy loss increases the probability of reference tokens, whereas the RGSP loss discourages symbol categories unsupported by the reference structure. Both objectives use reference categories during training. During inference, the model receives only the input image and directly generates SMILES, without accessing reference labels or applying label-based symbol masking.

## Manuscript preparation

An OpenAI language model assisted with English-language editing and manuscript formatting.

## 2.2 Overall Framework

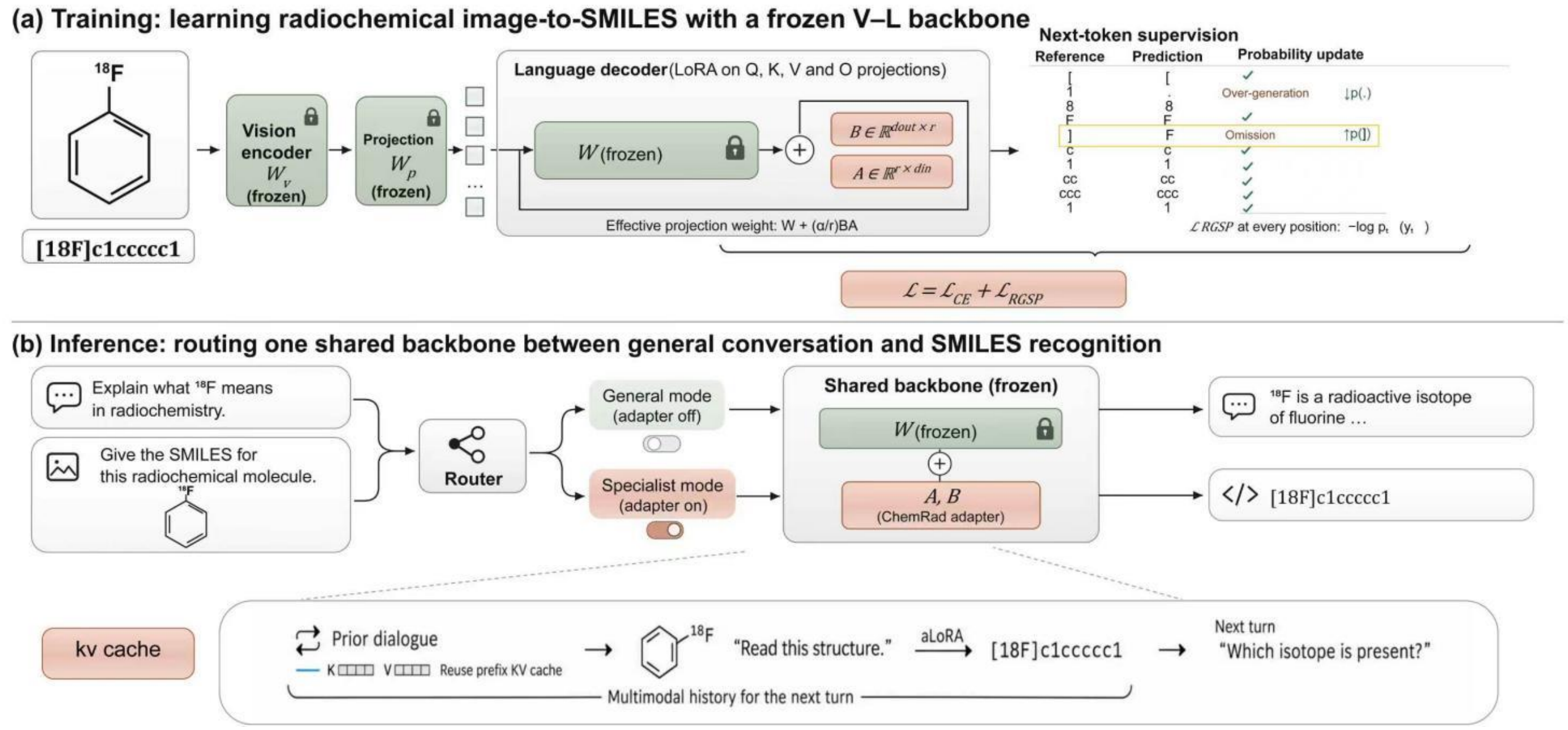

**Figure 1. Overview of the ChemRad-OCSR framework for radiochemistry-adapted OCSR learning and inference.**

Figure 1a shows the training workflow. ChemRad-OCSR adapts Qwen3-VL to recognize radiochemical-related structures using paired images and reference SMILES from general and radiochemical-related datasets. The backbone is frozen, and only the LoRA parameters in the Q, K, V, and O projections of the language decoder are optimized using cross-entropy and RGSP. Reference SMILES determine which symbol categories receive negative supervision at each next-token position, and category weights are set using symbol-error feedback. The next-token example illustrates two complementary training signals: lowering the probability of an extra component separator (.) and increasing the probability of an omitted closing bracket (]). RGSP is used only during training; inference requires neither reference SMILES nor computation of the RGSP loss.

Figure 1b shows how a task router switches between general dialogue and image-to-SMILES recognition within a single conversation. The two modes share the same frozen backbone. General dialogue runs with the adapter disabled, whereas structure recognition uses the ChemRad adapter. With aLoRA, the recognition turn can reuse the base-model KV cache for the shared prefix preceding the adapter invocation sequence.

## 2.3 Reference-Guided Symbol Penalties Generation for Radiochemistry

We use Qwen3-VL-4B-Instruct [30] as the multimodal foundation model. A visual encoder extracts features from molecular structure images, a cross-modal projection module maps these features to the language model, and an autoregressive language decoder generates SMILES.

We use LoRA [31] for parameter-efficient fine-tuning. For an original weight matrix W, the low-rank update is:

$$W' = W + \frac{\alpha}{r} BA$$

Here, W is the frozen original weight matrix, A and B are trainable low-rank matrices, r is the rank, and $\alpha$ is the scaling factor. We train LoRA adapters on the query, key, value, and output projections ($Q$, $K$, $V$, and $O$) in the language model’s self-attention layers. We set the rank to $r = 64$, the scaling parameter to $\alpha = 128$, and the dropout probability to 0.05, and keep all bias parameters frozen. The visual encoder, cross-modal projection, and original language-model weights remain frozen. Later stages load existing adapters for continued optimization rather than randomly reinitializing them. Detailed training hyperparameters are provided in Appendix D.

### 2.3.1 Structure Representations and Recognition Requirements of Isotope-Labeled Molecules

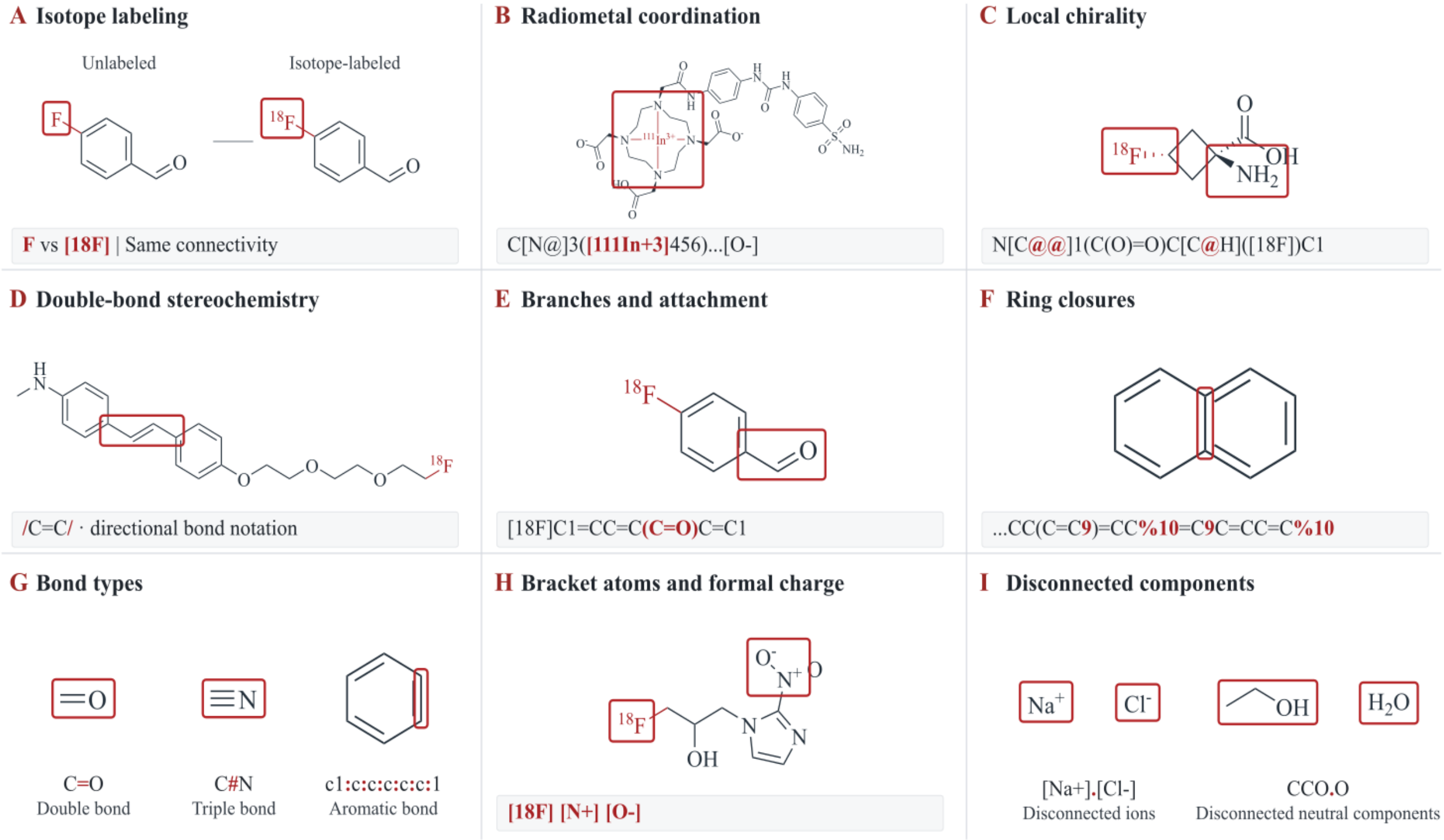

**Figure 2. Key structural information in isotope-labeled molecules and the corresponding SMILES representations.**

Isotope labels may denote stable or radioactive nuclides, which should be distinguished during data preparation and reporting [12]. In chemical structure diagrams, the mass number is usually shown as a superscript to the left of the element symbol [13]. In SMILES, it is written before the element symbol inside square brackets, as in [18F]. Figure 2 illustrates key structural features and their SMILES representations. Red boxes identify the relevant regions in the structure diagrams, and red text highlights the corresponding symbols or fragments in the SMILES examples below.

Figure 2A pairs an isotope-labeled structure with a constructed counterpart that has the same connectivity but no isotope label. If a model outputs F instead of [18F], it can recover the molecular skeleton correctly while losing the isotope label. Figure 2B illustrates radiometal coordination. Recovering the complete reference structure requires identifying the mass number, element, and formal charge encoded in [111In+3], as well as the surrounding connectivity. Some targeted radiopharmaceuticals also contain linkers and targeting moieties, so recognition must recover both local labels and the larger structure [14].

Panels C and D of Figure 2 illustrate local chirality and double-bond stereochemistry. Panels E–I of Figure 2 show branch attachment, ring closure, bond types, bracketed atom attributes and formal charges, and disconnected components [15]. When these features occur alongside isotope labels or metal centers, a single omitted or misplaced symbol can change the represented structure even if most of the skeleton is preserved.

Radiochemistry-related structures use the same SMILES syntax as other chemical structures. Their recognition requirements depend on which structural features occur and how they combine. We therefore assess overall recognition on general and specialized datasets and examine errors in key structural symbols. Canonical exact match requires agreement in the full canonical isomeric SMILES, including isotope labels and stereochemistry. SMILES validity and fingerprint-based similarity provide complementary information about whether a prediction can be parsed and how closely it resembles the reference structure.

### 2.3.2 SMILES Structural Symbols Relevant to Radiochemistry

In images of radiochemistry-related structures, closely spaced fragments can be difficult to distinguish as connected or separate, and faint or overlapping lines can obscure bond types and branch attachment points. For example, the model must determine whether a metal ion is shown as a separate component or connected to a ligand by an explicitly drawn coordination bond. Table 1 summarizes these and other structural notations used in SMILES.

**Table 1. Main structural symbols in SMILES and their meanings**

| Symbol category | Symbols | Structural meaning |
| --- | --- | --- |
| Branches | ( , ) | Represent branches and their attachment positions |
| Ring closure | 0-9 , % | Mark atoms to be connected as a pair |
| Bond types | = , # , : | Represent double, triple, and aromatic bonds |
| Bracketed atoms | [ , ] | Contain isotope, element, charge, chirality, and other atomic properties |
| Formal charge | + , - | Represent formal charges of bracketed atoms |
| Stereochemistry | @ , @@ , / , \ | Encode local chirality and double-bond directions |
| Component separation | . | Separate disconnected components |

### 2.3.3 Reference-Guided Penalty to Structural-Symbol Generation

Unlikelihood training (UL) supplements cross-entropy supervision with a negative training signal by lowering the predicted probability of undesirable candidate tokens [10].

At output position $t$, let $N_t$ denote the negative candidate token set. The standard token-level UL loss is:

$$\ell_{UL,t} = -\sum_{v \in N_t} \log[1 - p_\theta(v|I, y_{<t})]$$

Here, $N_t$ excludes the reference token at the current position, and $p_\theta(v|I, y_{<t})$ is the predicted probability of token $v$ given the image and reference sequence prefix. Higher negative-candidate probabilities incur larger penalties; an empty candidate set contributes zero. Cross-entropy increases the probability of reference tokens, whereas UL lowers that of negative candidates.

Structural symbols in SMILES have legitimate uses and cannot be globally suppressed using a fixed blacklist. Applying UL to OCSR requires determining which negative candidates are applicable and how strongly to penalize them based on the reference. Standard token-level UL penalizes negative candidates individually, whereas the category penalty below uses their total probability. Both have an unlikelihood form but differ in computation.

We therefore build the Reference-Guided Symbol Penalties (RSGP) on the existing UL objective, using reference structural properties and prediction error feedback to determine penalty applicability and category weights, respectively.

The extension has two components: sample-level label-conditioned constraints derived from reference SMILES and category-specific penalty strengths dynamically configured according to observed overgeneration rates.

*Label-conditioned constraints.* For symbol category $k$, if the reference SMILES lacks the corresponding structural property, the model is penalized for assigning probability to tokens in that category at valid target positions. If the reference contains the property, no category penalty is applied. Let $i$ denotes the sample index, $t$ denotes the token position in the reference SMILES, and $k$ the symbol category. Let $p_{i,t,k}$ be the summed predicted probability of tokens in the category and $\mathcal{M}_k$ the set of valid target positions in samples whose reference labels lack the property. The category penalty is defined as:

$$\mathcal{L}_{\mathrm{neg,k}} = -\frac{1}{|\mathcal{M}_k|} \sum\nolimits_{(i,t)\in\mathcal{M}_k} \log(1 - p_{i,t,k})$$

When $\mathcal{M}_k$ is empty, the corresponding penalty is zero. Therefore, if the reference label contains the corresponding property, no negative penalty is imposed and the associated tokens are supervised solely by the cross-entropy loss.

*Error-feedback-driven category weights.* Error frequencies and recognition difficulties differ across symbol categories. RGSP therefore estimates category-specific overgeneration rates from predictions, adds an error-feedback increment to the base weight, and imposes an upper bound on the resulting penalty. The target penalty weight for category $k$ is:

$$\widehat{w}_k = \min(w_{\max}, w_{\text{base}} + \beta h_k)$$

For symbol category $k$, we estimate the overgeneration rate $h_k$ from predictions generated by the common initialization checkpoint. Among examples whose reference SMILES contains no symbol from that category, this rate is the proportion whose predicted SMILES contains at least one such symbol. The feedback generator starts with a base penalty weight $w_{base}$ specified in its configuration and adds $\beta h_k$, where $\beta$ scales the contribution of the observed error rate. The resulting candidate weight $\widehat{w}_k$ is capped at $w_{max}$. In the joint loss, $w_k$ denotes the category weight loaded from the training configuration. Categories disabled in the configuration have zero weight. For each training example, the reference SMILES determines which categories are eligible for a penalty. If the reference contains no symbol from a given category, the unlikelihood loss penalizes the probability mass assigned to its associated tokens at each valid target token position, with the penalty scaled by the configured category weight. The joint training objective is given below.

$$\mathcal{L} = \mathcal{L}_{\text{CE}} + \sum\nolimits_{k} w_k \mathcal{L}_{\text{neg,k}}$$

Here, $\mathcal{L}_{\text{CE}}$ is the cross-entropy loss on the reference sequence and $w_k$ is the category weight actually used during training. Feedback in RGSP is used to determine the generation and configuration of category weights, rather than a prescribed fixed ratio between total UL and CE losses.

RGSP does not introduce a new unlikelihood loss. It combines an existing UL objective with SMILES structural properties and symbol error feedback to form a conditional training strategy for symbol overgeneration. Dynamic adjustment refers to feedback-driven category-weight configuration, not online weight updates at every training step.

RGSP is a fine-tuning strategy that combines next-token unlikelihood penalties with feedback-driven weighting of SMILES symbol categories. At each valid next-token prediction position, RGSP penalizes the total probability assigned to tokens associated with symbol categories absent from the reference SMILES. The weight for each category is determined before fine-tuning using its observed overgeneration rate.

## 2.4 Training Strategy with Data Replay

As discussed in Section 2.3.1, general OCSR and radiochemistry-related OCSR use the same SMILES syntax, but their datasets differ in the prevalence and combinations of structural features such as isotopic labels, metal centers, formal charges, and complex connectivity. Fine-tuning exclusively on radiochemistry-related examples may bias the model toward these patterns and weaken its recognition of general chemical structures. To mitigate this risk, ChemRad-OCSR uses data replay during radiochemistry adaptation. At successive training stages, we reuse a subset of previously seen general OCSR image–SMILES pairs alongside radiochemistry-related pairs. This strategy maintains exposure to general structures and drawing styles while the model learns specialized structures, with the aim of mitigating forgetting [28,29].

**Table 2. Multistage training strategy and adapter inheritance**

| Stage | Training strategy | Training records (n) | Replay source | Radioactive label (%) | No radioactive label (%) |
| --- | --- | --- | --- | --- | --- |
| 1. Base model | — | — | — | — | — |
| 2. Early adaptation | CE | Multiple datasets | Unverified | — | — |
| | CE + RGSP | 220000 | Unverified | 0.34% | 99.66% |
| 3. Mixed training | CE + RGSP | 112628 | Historical samples* | 44.94% | 55.06% |
| | CE + RGSP | 1000000 | V4 + historical* | 3.60% | 96.40% |
| 4. Final training | CE + RGSP (1.5×) | 3011875 | Unquantified | 1.30% | 98.70% |
| 5. Final model | Inference | — | — | — | — |

As summarized in Table 2, the ChemRad-OCSR workflow comprises five stages: foundation model initialization, early domain training, mixed training with data replay, final training with symbol penalties, and preparation of the final model for evaluation and inference. In the third stage, a subset of general OCSR image–SMILES pairs used in earlier training is combined with radiochemistry-related pairs, and the existing LoRA adapter is further trained on this mixture. Section 3.1 describes the sources and composition of the training datasets. Appendix C reports supplementary experiments on different proportions of radiochemistry-related samples.

# 3 Datasets

Training data are used to develop general and radiochemical structure-recognition capabilities, whereas evaluation data are used to assess performance across structural and image-distribution variations. This section describes dataset sources, image acquisition, and structural composition. It also distinguishing among training-set overlap checks, cross-test-set deduplication, and label filtering procedures used for structural analysis.

## 3.1 Training Data

Training dataset were assembled from chemical databases, publicly available OCSR datasets, and a specialized radiochemical dataset curated by the authors. The public datasets contribute general chemical structure images and molecular labels, whereas the radiochemical dataset focuses on isotope-labeled and radiometal-containing molecules. Radiochemical structures were obtained primarily from PubChem [26] through targeted retrieval and screening of relevant records. Provenance information, including molecular labels, image sources, and references, was retained for all samples. Molecular images were obtained either directly from source databases and publications or generated from molecular structure labels using cheminformatics software. To increase diversity in molecular depictions, all structures were rendered using RDKit and Indigo, and structures that produced rendering errors were excluded. For the author-curated radiochemical dataset, additional molecular depictions were manually prepared using ChemDraw. Table 3 lists the composition of the 3M training library used for the model. It contains totally 3,011,875 image–SMILES records. Later stages of training mixed public patent images, real literature images, software-rendered molecular depictions, and stereochemical-focused samples [3,6,9,19].

**Table 3. Data Sources and Record Counts in the Final-Stage Training Set**

| Source | Tool | Records |
| --- | --- | --- |
| PubChem / Indigo renderings | Indigo renderings of PubChem structural labels [3,26] | 995079 |
| PubChem / RDKit renderings | RDKit redrawings of PubChem structural labels [24,26] | 942841 |
| USPTO-related records | Public patent structures and images [3,19] | 466752 |
| ChemDraw renderings | Author-assembled ChemDraw renderings | 195992 |
| PubChem downloaded images | Images acquired from PubChem [26] | 192702 |
| Stereochemistry supplement | MolSight stereochemistry-related records [9] | 149801 |
| Real literature images | MolParser real-image records [6] | 35990 |
| Historical-style replay | Replay of earlier structure drawings and styles | 32718 |
| Total | Frozen final-stage training library | 3011875 |

## 3.2 ChemRad-Eval

ChemRad-Eval provides the evaluation datasets and scoring framework used in this study. The companion data paper presents detailed analyses of dataset provenance, structural composition, reference-label quality, and overlap checks, together with the scoring protocol and cross-model benchmark results. Here, we summarize the data sources, evaluation sample counts, and overlap-check procedures needed to interpret the ChemRad-OCSR experiments.

### 3.2.1 Public General OCSR Datasets

General chemical evaluation covers software-rendered molecular depictions from SMILES strings, patent-derived images, and molecular structure images extracted from scientific publications. Public datasets follow existing releases or benchmark compilations [3,16–24]. The RDKit, Indigo, and ChemDraw datasets were generated from overlapping sets of molecular structures using different rendering software. The RDKit set is redrawn from shared labels, and Indigo and ChemDraw share molecular sources. Table 4 lists both the standard scoring counts for the main results and the counts used for structural stratification.

**Table 4. Sources and sample counts of the general chemical evaluation datasets**

| Dataset | Source | Scoring count |
|---|---|---|
| Indigo | Indigo-rendered drawings in the public benchmark [3] | 5704 |
| ChemDraw | ChemDraw-rendered drawings in the public benchmark [3] | 5704 |
| RDKit | RDKit-rendered drawings from shared structural labels [3,24] | 5704 |
| ACS | ACS literature structure images; public benchmark version [3] | 331 |
| CLEF | CLEF-IP patent structure images; public evaluation version [16] | 991 |
| JPO | Japanese patent structure images; public evaluation subset [17,20] | 449 |
| USPTO | US patent structure images; public validation set [19,20] | 5668 |
| UOB | Public chemical structure recognition benchmark compilation [18,21] | 4972 |
| Staker | Frozen retained manifest of patent structure recognition data [22] | 22796 |
| Wild | Real literature structure images; historical labeled manifest [23] | 4821 |
| **Total** | | 57140 |

### 3.2.2 Author-Assembled Specialized Radiochemical Datasets

Specialized evaluation uses four datasets. Radiochemical95 consists of original molecular structure images of radiopharmaceuticals collected by the authors from research papers, paired with reference SMILES. Chelator100 comprises 100 ChemDraw-rendered chemical structure images, including structures with isotope labels ($n = 8$), metal atoms ($n = 13$), formal charges ($n = 27$), stereochemical annotations ($n = 11$), and multiple disconnected components ($n = 28$). These categories are not mutually exclusive. PubChem radiochemical300 contains structures and images of isotope-labeled molecules downloaded from PubChem [26]. The Additional radiochemical2746 set was assembled from a search for PubChem radiochemical structure candidates and deduplication against existing evaluation sets. Images from original publications, databases, and ChemDraw renderings are distinguished by source, and results are reported separately for each source. The sources and scoring counts are listed in Table 5.

**Table 5. Sources and sample counts of the specialized-structure evaluation datasets**

| Dataset | Image acquisition | Count |
| --- | --- | --- |
| Radiochemical95 | Original structure images collected from research papers | 95 |
| Chelator100 | Author-assembled specialized structures rendered with ChemDraw | 100 |
| PubChem radiochemical datasets | Structural labels and images acquired from PubChem, comprising the original 300-record set and the additional 2746-record set [26] | 3046 |
| Total | | 3241 |

## 3.3 Training-Set Overlap Checks and Decontamination

We checked the evaluation datasets for overlap with a pool of 4,588,800 training-candidate records. Records were identified as overlapping when they shared either the same canonical isomeric SMILES or a matching source-image path with a training-candidate record. The two criteria were combined so that each overlapping record was counted once.

The ten general OCSR datasets—Indigo, ChemDraw, RDKit, ACS, CLEF, JPO, USPTO, UOB, Staker, and MolRecBench-Wild [3,16–24]—contained 85,415 original manifest entries. The overlap check removed 28,020 entries (32.80%), leaving 57,395. Most removals occurred in Staker, where 27,204 of 50,000 entries (54.41%) overlapped with the candidate pool. UOB and USPTO had 768 of 5,740 entries (13.38%) and 48 of 5,718 entries (0.84%) removed, respectively. No matches were found in the remaining seven general datasets within this candidate pool. Figure 3A presents the removed and retained fractions.

Figure 3B summarizes the specialized datasets used for structural analysis. Of the 3,241 records, 3,233 were retained, comprising 87 Radiochemical95 records, 100 Chelator100 records, and 3,046 PubChem records.

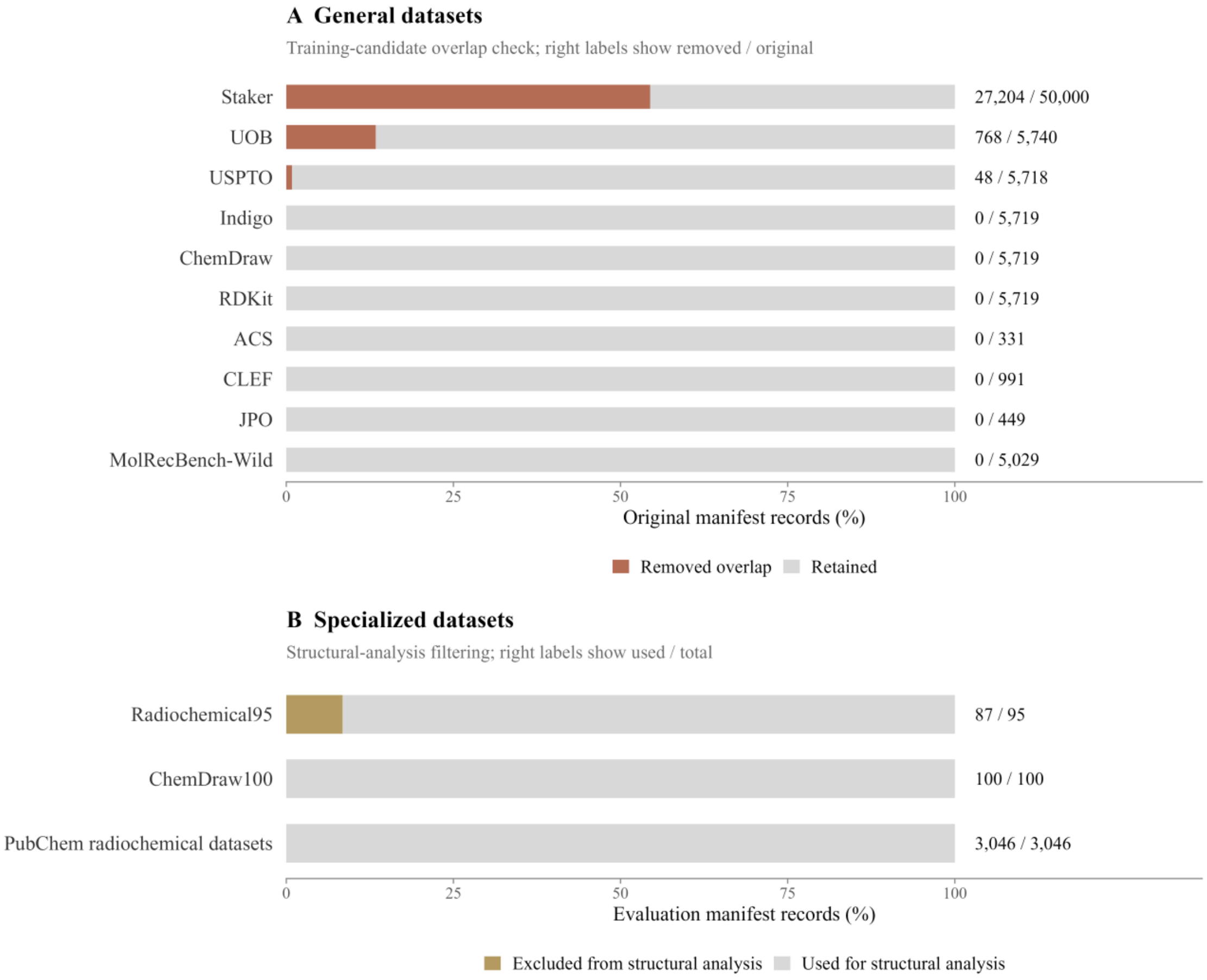

**Figure 3. Evaluation dataset screening. (A) Overlap between general OCSR evaluation datasets and the training-candidate pool. (B) Records retained for specialized structural analysis.**

# 4 Experiments and Results

The following sets of experiments were performed:

*1. OCSR benchmark evaluation.* We evaluate ChemRad-OCSR on general chemical and specialized radiochemical structure recognition and analyze performance across structural categories. We compare it with six OCSR models: DECIMER, MolScribe, MolNexTR, Img2Mol, MolGrapher, and MolSight. We also include the official Qwen3-VL-4B-Instruct model [30] without the trained LoRA adapter as a baseline to quantify the overall gains from radiochemistry-specific adaptation.

*2. Effect of RGSP on recognition performance.* To assess whether RGSP improves recognition over continued cross-entropy (CE) training, we compare the best observed checkpoints of the two branches on the same 17 test manifests. Both branches start from the same checkpoint. We report canonical exact-match accuracy, SMILES validity, and mean Tanimoto similarity. Appendix A provides detailed structural metrics, and Appendix C summarizes exploratory experiments on training data ratios. We rank exact-match results only when the scoring denominator and evaluation protocol are the same. We report error counts, audit counts, and historical results obtained under different protocols descriptively.

*3. Multi-turn evaluation of LoRA adapter switching.* We test whether ChemRad-OCSR can switch between general-purpose question answering and specialized molecular structure recognition within the same conversation. The evaluation uses 200 molecular structure images and 200 nonchemical images that test whether the router leaves the adapter inactive. We compare automatic routing with oracle routing, in which the correct route is supplied. We measure recognition accuracy, missed and false activations, and question-answering accuracy before and after the recognition turn. We also verify that activated LoRA (aLoRA) reuses the cached key and value states of the shared conversation prefix.

## 4.1 Performance Metrics

We evaluate recognition using canonical exact accuracy, SMILES validity, and fingerprint-based Tanimoto similarity. We use dataset-level macro-averaged canonical exact accuracy to summarize results across datasets and structural groups.

**Canonical exact accuracy.** We canonicalize the predicted and reference SMILES with RDKit [24], preserving isotope labels and stereochemistry. For a dataset of $N$ evaluation samples, $e_i$ equals 1 if both SMILES can be parsed and their canonical isomeric SMILES are identical, and 0 otherwise. Missing or invalid predictions count as incorrect.

$$\text{Exact} = \frac{100}{N} \sum_{i=1}^{N} e_i$$

**SMILES validity.** Let $v_i$ equal 1 if RDKit parses the predicted SMILES and 0 otherwise. The percentage of valid predictions is computed over all $N$ evaluation samples.

$$\text{Validity} = \frac{100}{N} \sum_{i=1}^{N} v_i$$

**Fingerprint-based Tanimoto similarity.** We compute 2,048-bit Morgan fingerprints with radius 2 and chirality encoding disabled. Let $A_i$ and $B_i$ be the sets of active bits in the reference and prediction fingerprints, respectively, and let $\mathcal{V}$ contain the pairs for which both SMILES can be parsed. The pairwise similarity and its mean are defined as follows.

$$T_i = \frac{|A_i \cap B_i|}{|A_i| + |B_i| - |A_i \cap B_i|}, \qquad \overline{T} = \frac{1}{|\mathcal{V}|} \sum_{i \in \mathcal{V}} T_i$$

The mean is reported as not applicable if there are no valid pairs. Higher scores indicate greater fingerprint similarity. Exact accuracy separately evaluates full agreement, including isotope labels and stereochemistry.

**Macro-averaged canonical exact accuracy.** We stratify samples within each dataset by sequence length, branching, ring count, formal charge, stereochemistry, component count, isotope labeling, and metal content. A molecule appearing in multiple datasets can contribute to each dataset in which it meets the group criterion.

To weight datasets equally [25], we calculate exact accuracy for group g separately in each dataset containing that group, then average the resulting scores.

$$\mathrm{MacroExact}_{m,g} = \frac{100}{K_g} \sum_{d \in \mathcal{D}_g} \frac{c_{m,d,g}}{n_{d,g}}$$

Here, the sum runs over the datasets containing group g, and K is the number of such datasets for that group. For each dataset, the numerator counts exact matches by model m in group g, and the denominator counts the evaluation samples in that group. Datasets with no samples in a group are excluded from that group’s average. Models use the same samples and participating datasets within each group. For the overall cross-dataset summary, we apply the same rule without stratification.

## 4.2 General Chemical Recognition

### 4.2.1 Overall Performance Across External Validation Sets

**Table 6. Canonical exact accuracy on general OCSR external validation sets (%)**

| Model | Rendered Structure Images | | | Real-World Images from Patent and Literature Archives | | | | | | |
| --- | --- | --- | --- | --- | --- | --- | --- | --- | --- | --- |
| | **Indigo** | **ChemDraw** | **RDKit** | **ACS** | **CLEF** | **JPO** | **USPTO** | **UOB** | **Staker** | **Wild** |
| **DECIMER** | 95.88 | **94.42** | 88.88 | 29.61 | 71.44 | 71.71 | 56.93 | 85.82 | 62.92 | 14.58 |
| **MolScribe** | **96.39** | 93.22 | 69.76 | **61.63** | 79.82 | 76.84 | **92.89** | **86.30** | **84.72** | 18.96 |
| **MolNexTR** | 90.04 | 87.20 | 76.40 | 51.96 | 70.53 | 53.01 | 79.18 | 82.14 | 80.84 | 17.51 |
| **Img2Mol (local)** | 55.10 | 43.00 | 43.81 | 20.54 | 16.65 | 35.86 | 25.02 | 67.84 | 21.57 | 9.52 |
| **MolGrapher** | 69.79 | 69.95 | 27.56 | 37.16 | 48.54 | 61.02 | 63.36 | 83.85 | 0.09 | 11.93 |
| **MolSight** | 94.05 | 92.46 | **90.13** | 56.19 | 81.63 | 73.72 | 91.90 | 86.04 | 82.69 | 6.95 |
| **Baseline (Qwen3-VL-4B-Instruct, frozen)** | 0.47 | 0.25 | 0.67 | 0.60 | 0.50 | 0.67 | 0.07 | 0.95 | 0.47 | 1.18 |
| **ChemRad-OCSR** | 90.73 | 93.99 | 73.30 | 52.87 | **87.49** | **79.29** | 89.54 | 80.65 | 51.79 | **20.49** |

Table 6 compares ChemRad-OCSR with six state-of-the-art OCSR models on ten general-chemical external validation sets. These comprise rendered structure images and real-world images from patent and literature archives. The Qwen3-VL-4B-Instruct baseline without LoRA adaptation achieves near-zero accuracy across all datasets, confirming that chemistry-specific fine-tuning is essential for practical OCSR performance.

On rendered structure image datasets, ChemRad-OCSR achieves 93.99% accuracy on ChemDraw, only 0.43 percentage points below DECIMER (94.42%). However, performance drops relative to the best competing model on the other rendering styles, reaching 90.73% on Indigo versus 96.39% for MolScribe and 73.30% on RDKit versus 90.13% for MolSight. Because the Indigo, ChemDraw, and RDKit datasets are generated from the same molecular labels and differ primarily in rendering style, these results indicate that ChemRad-OCSR remains sensitive to certain rendering characteristics. While the model generalizes well to ChemDraw and Indigo depictions, recognition accuracy declines substantially on RDKit-rendered structures.

On patent- and catalog-derived datasets, ChemRad-OCSR achieves 87.49% canonical exact accuracy on CLEF and 79.29% on JPO, exceeding the best competing model results by 5.86 and 2.45 percentage points, respectively. However, performance is lower on USPTO and UOB, reaching 89.54% and 80.65% compared with MolScribe’s 92.89% and 86.30%. The largest deficit occurs on Staker, where ChemRad-OCSR attains 51.79% versus 84.72% for MolScribe, a difference of 32.93 percentage points. These results indicate that gains on some patent-image datasets do not consistently transfer across different sources and image distributions.

On literature-derived images, ChemRad-OCSR achieves 52.87% canonical exact accuracy on ACS, trailing MolScribe by 8.76 percentage points, indicating substantial challenges remain for real literature images. On Wild, ChemRad-OCSR reaches 20.49%, exceeding the best external result by 1.53 percentage points, but absolute accuracy remains low. Overall, the ChemRad-OCSR performs strongly on ChemDraw, CLEF, and JPO, whereas RDKit, ACS, and particularly Staker remain challenging distributions.

Overall, ChemRad-OCSR performs strongly on ChemDraw, CLEF, and JPO, while its lower accuracy on RDKit, ACS, and particularly Staker indicates sensitivity to differences across image sources. The structural analyses in Sections 4.2.2 and 4.2.3 further show lower accuracy on long sequences, highly branched structures, and structures containing formal charges or stereochemical markers. Detailed results for individual datasets are provided in Appendix A.

### 4.2.2 Stratified Performance by SMILES Length, Branch Count, and Ring Count

To evaluate model performance across different chemical structural classes, molecules are stratified into groups by SMILES length (≤ 50, 51–100, and >100 characters), branch length (0, 1–3, ≥4 branches), and ring counts (0, 1–2, ≥3 rings). Branch length is measured by the number of opening parentheses in SMILES, and ring counts by the number of RDKit ring sets. In total, we obtain 49,758 within-dataset unique samples with valid predictions from all eight models.

**Table 7. General exact-match accuracy by SMILES length, branch count and ring count (%)**

| Structural group | Short ≤50 chars | Medium 51–100 chars | Long >100 chars | No branches | 1–3 branches | ≥4 branches | No rings | 1–2 rings | ≥3 rings |
| --- | --- | --- | --- | --- | --- | --- | --- | --- | --- |
| **n / K** | **35559 / 10** | **13494 / 10** | **705 / 8** | **1191 / 10** | **21753 / 10** | **26814 / 10** | **1797 / 10** | **20747 / 10** | **27214 / 10** |
| **DECIMER** | 74.43 | 66.72 | **36.63** | 71.21 | 74.13 | 69.80 | 52.98 | 72.91 | 72.05 |
| **MolScribe** | **87.09** | **75.45** | 31.39 | **89.27** | **87.58** | **77.85** | 69.09 | **84.67** | **81.35** |
| **MolNexTR** | 77.37 | 68.64 | 24.78 | 76.21 | 78.32 | 71.58 | 54.97 | 75.60 | 74.05 |
| **Img2Mol** | 47.92 | 19.30 | 0.00 | 49.39 | 47.99 | 29.04 | 27.84 | 46.31 | 29.58 |
| **MolGrapher** | 59.63 | 39.76 | 7.66 | 56.22 | 59.98 | 45.38 | 31.32 | 56.78 | 49.79 |
| **MolSight** | 81.96 | 75.30 | 30.34 | 80.16 | 81.40 | 77.56 | 68.81 | 80.32 | 79.80 |
| **Baseline** | 1.05 | 0.00 | 0.00 | 2.53 | 0.85 | 0.40 | 2.42 | 1.33 | 0.02 |
| **ChemRad-OCSR** | 83.29 | 67.98 | 28.49 | 84.93 | 82.89 | 72.70 | **71.58** | 82.44 | 75.21 |

Table 7 shows a clear decline in performance with increasing structural complexity. ChemRad-OCSR achieves canonical exact accuracies of 83.29%, 67.98%, and 28.49% for short, medium, and long SMILES sequences, respectively, indicating that long molecular representations remain particularly challenging. Performance also decreases with increasing branch and ring complexity, from 84.93% for unbranched structures to 72.70% for structures with ≥4 branches, and from 82.44% for 1-2-ring structures to 75.21% for structures with ≥3 rings. Across most strata, ChemRad-OCSR performs competitively but generally trails MolScribe, except for acyclic structures, where it achieves the highest accuracy (71.58%). Overall, sequence length appears to have a greater impact on recognition accuracy than branch or ring complexity.

### 4.2.3 Stratified Performance by Formal Charge, Stereochemistry and Multicomponent Structures

**Table 8. General exact-match accuracy by formal charge, stereochemistry and component count (%)**

| Model | No formal charge | Formal charge present | No stereo label | Stereo label present | Single component | Multiple components |
| --- | --- | --- | --- | --- | --- | --- |
| **n / K** | **47846 / 10** | **1912 / 10** | **40053 / 10** | **9705 / 10** | **49196 / 10** | **562 / 9** |
| **DECIMER** | 72.37 | 68.38 | 75.18 | 54.27 | 72.24 | **49.10** |
| **MolScribe** | **83.24** | **72.59** | **85.50** | **67.82** | **83.35** | 31.24 |
| **MolNexTR** | 75.14 | 66.41 | 77.84 | 60.27 | 75.62 | 23.80 |
| **Img2Mol** | 36.64 | 33.72 | 46.39 | 0.00 | 37.13 | 0.00 |

| Model | No formal charge | Formal charge present | No stereo label | Stereo label present | Single component | Multiple components |
| --- | --- | --- | --- | --- | --- | --- |
| **n / K** | **47846 / 10** | **1912 / 10** | **40053 / 10** | **9705 / 10** | **49196 / 10** | **562 / 9** |
| **MolGrapher** | 51.91 | 41.41 | 66.79 | 0.01 | 52.17 | 0.00 |
| **MolSight** | 79.92 | 67.39 | 83.62 | 60.48 | 80.25 | 31.32 |
| **Baseline** | 0.75 | 0.12 | 0.90 | 0.03 | 0.72 | 0.09 |
| **ChemRad-OCSR** | 78.87 | 64.87 | 82.24 | 60.29 | 78.82 | 48.75 |

Table 8 reports macro-averaged canonical exact accuracy stratified by the presence of formal charge, stereochemistry, and multiple components. ChemRad-OCSR achieves 64.87% accuracy for structures with formal charges, compared with 78.87% without charges. Similarly, accuracy decreases from 82.24% to 60.29% when stereochemical labels are present.

For multicomponent structures, ChemRad-OCSR achieves a macro-averaged accuracy of 48.75%, comparable to DECIMER (49.10%) and higher than MolScribe (31.24%). The multicomponent group is represented in nine datasets, compared with ten for single-component structures, therefore reflects a slightly different dataset composition.

## 4.3 Specialized Radiochemical Structure Recognition

### 4.3.1 Overall Performance Across Specialized Radiochemical and Supplementary Long-Sequence Validation Sets

**Table 9. Canonical exact accuracy on specialized radiochemical external validation sets (%)**

| Model | Radiochemical95 (n = 95) | Chelator100 (n = 100) | Combined radiochemistry-related set (n = 3704) |
| --- | --- | --- | --- |
| DECIMER | 24.21 | 65.00 | 14.77 |
| MolScribe | 26.32 | 16.00 | 5.02 |
| MolNexTR | 17.89 | 12.00 | 3.62 |
| Img2Mol (local) | 0.00 | 31.00 | 0.89 |
| MolGrapher | 0.00 | 0.00 | 1.35 |
| MolSight | 45.26 | 33.00 | 0.13 |
| Baseline | 0.00 | 0.00 | 0.05 |
| ChemRad-OCSR | **58.95** | **83.00** | **67.85** |

Table 9 shows that ChemRad-OCSR achieves the highest Canonical Exact among the evaluated models on all three radiochemistry-related evaluation sets. All 95 Radiochemical95 records contributed to the overall score, and 87 of these were retained for structural stratification (Figure 3B). The model reaches 58.95% on Radiochemical95, 83.00% onChelator100, and 67.85% on the combined set of 3704 unique structures. These results exceed the strongest external model on each set by 13.69, 18.00, and 53.08 percentage points, respectively. On the combined set, ChemRad-OCSR correctly recognizes 2513 structures, demonstrating that its advantage extends beyond the two small evaluation sets.

Performance on very long structures remains limited. The component results in Appendix A show that ChemRad-OCSR achieves 6.67% on the original SMILES >100 subset, compared with 47.67% for DECIMER. Thus, the improvement in overall radiochemistry-aware recognition is accompanied by a substantial remaining gap in the complete recovery of very long structures.

The long-sequence components are included in the combined score. Their individual results in Appendix A provide a supplementary view of sequence-length limitations. In particular, ChemRad-OCSR obtains 6.67% on the original SMILES >100 component, compared with 47.67% for DECIMER, indicating that complete recovery of very long structures remains difficult.

### 4.3.2 Stratified Performance by Sequence Length of Specialized Radiochemical Structures

**Table 10. Macro-averaged canonical exact accuracy by sequence length on specialized radiochemical external validation sets (%)**

| Model | Short ≤50 chars | Medium 51–100 chars | Long >100 chars |
| --- | --- | --- | --- |
| **n / K** | **2006 / 4** | **983 / 4** | **244 / 4** |
| **DECIMER** | 29.01 | 35.58 | 4.48 |
| **MolScribe** | 12.71 | 15.27 | 2.17 |
| **MolNexTR** | 10.10 | 10.83 | 1.09 |
| **Img2Mol** | 12.16 | 8.13 | 0.00 |
| **MolGrapher** | 0.00 | 0.00 | 0.00 |
| **MolSight** | 25.23 | 23.89 | 3.74 |
| **Baseline** | 0.03 | 0.00 | 0.00 |
| **ChemRad-OCSR** | **88.17** | **76.07** | **11.91** |

Table 10 reports macro-averaged canonical exact accuracy for short, medium, and long SMILES on the specialized radiochemical validation sets. ChemRad-OCSR achieves 88.17%, 76.07%, and 11.91% accuracy for short (≤50 chars), medium (51–100 chars), and long (>100 chars) SMILES, respectively. ChemRad-OCSR outperforms all competing models across all three length categories, with the largest margins observed for short and medium sequences. DECIMER achieves the highest accuracy among the competing models in each length group, but remains well below ChemRad-OCSR.

In general, accuracy reduces substantially as SMILES length increases. As observed, the decline is particularly pronounced for long structures with metal centers, longer linkers, and more stereochemical labels.

### 4.3.3 Stratified Performance by Nuclide-Containing Structures

Categories are defined by nuclide mass number and element as explicitly recorded in the reference SMILES. Structures containing multiple nuclides retain their corresponding nuclide-combination labels, whereas categories with fewer than 20 molecules are merged into a single category. Samples without explicit isotope labels are listed separately. For each category, accuracy is averaged across 4 specialized radiochemical datasets containing samples from that category.

**Table 11. Specialized exact-match accuracy by nuclide type (%)**

| Nuclide | 18F | 11C | 125I | 14C | 123I | 131I | 124I | 211At | 35S | 13N | 32P | 99Tc | Other nuclide combinations (<20 each) |
| --- | --- | --- | --- | --- | --- | --- | --- | --- | --- | --- | --- | --- | --- |
| **n / K** | **1769 / 4** | **281 / 3** | **257 / 3** | **210 / 1** | **185 / 2** | **95 / 2** | **55 / 2** | **42 / 2** | **36 / 1** | **25 / 2** | **24 / 2** | **21 / 2** | **135 / 4** |
| **DECIMER** | 9.62 | 16.12 | 40.03 | 17.14 | 4.37 | 2.72 | 0.93 | 0.00 | 0.00 | 0.00 | 0.00 | 2.50 | 2.42 |
| **MolScribe** | 9.07 | 7.54 | 11.25 | 0.00 | 0.00 | 0.00 | 0.00 | 0.00 | 0.00 | 0.00 | 0.00 | 0.00 | 9.51 |
| **MolNexTR** | 6.05 | 0.00 | 33.33 | 0.95 | 0.00 | 0.00 | 0.00 | 0.00 | 0.00 | 0.00 | 0.00 | 0.00 | 1.09 |
| **Img2Mol** | 0.00 | 0.00 | 0.00 | 0.00 | 0.00 | 0.00 | 0.00 | 0.00 | 0.00 | 0.00 | 0.00 | 0.00 | 0.00 |
| **MolGrapher** | 0.00 | 0.00 | 0.00 | 0.00 | 0.00 | 0.00 | 0.00 | 0.00 | 0.00 | 0.00 | 0.00 | 0.00 | 0.00 |
| **MolSight** | 15.52 | 14.81 | 33.33 | 0.00 | 0.00 | 0.00 | 0.00 | 0.00 | 0.00 | 0.00 | 0.00 | 0.00 | 0.00 |
| **Baseline** | 0.03 | 0.00 | 0.00 | 0.00 | 0.00 | 0.00 | 0.00 | 0.00 | 0.00 | 0.00 | 0.00 | 0.00 | 0.00 |
| **ChemRad-OCSR** | **65.00** | **82.05** | **73.08** | **66.67** | **86.61** | **88.04** | **91.67** | **34.62** | **30.56** | **61.31** | **19.57** | **7.50** | **37.03** |

Table 11 summarizes performance across radionuclide categories defined by the isotope labels present in the reference SMLES. ChemRad-OCSR achieves the highest accuracies in every category, substantially outperforming all baseline models. Accuracy exceeds 80% for several common radionuclides, including $^{11}C$ (82.05%),$^{123}I$ (86.61%), $^{131}I$ (88.04%), $^{124}I$ (91.67%). For the largest category, $^{18}F$, ChemRad-OCSR achieves an accuracy of 65%.

Nevertheless, some competing models, particularly DECIMER and MolSight, demonstrate limited capability for recognizing nuclide-labeled structures, achieving non-zero accuracy in several radionuclide categories. However, their performance remains consistently and substantially lower than that of ChemRad-OCSR across all categories, indicating that the proposed model generalizes more effectively to diverse radiochemical structures.

The reported values represent whole-molecule canonical exact match rates and are therefore influenced by the overall structural characteristics of molecules within each radionuclide category. In addition, category sizes and dataset coverage very considerably, with $K$ ranging from 1 to 4 and sample counts ranging from 21 to 1,769. Consequently, categories with limited support are expected to yield less stable estimates than larger categories, such as $^{18}F$.

### 4.3.4 Stratified Performance by Radionuclide Labeling and Metal Content

We identify explicitly labeled radionuclides in the reference SMILES by matching the element and mass number of each labeled atom to the ground-state entries in NUBASE2020 [27]. A sample enters the radiometal group if at least one radionuclide label occurs on a metal atom. We split the remaining radionuclide-labeled samples by whether their reference structures contain a metal atom. The fourth group comprises 101 samples without isotope labels and three samples with only stable isotope labels. The classification uses the stored labels without inferring nuclear isomeric states. Table 12 gives the results for each property group.

**Table 12. Specialized exact-match accuracy by radionuclide label and metal content (%)**

| Model | Radionuclide label, no metal | Nonmetal radionuclide label, metal present | Radiometal label | No explicit radionuclide label |
| --- | --- | --- | --- | --- |
| $n / K$ | 3055 / 4 | 14 / 2 | 63 / 2 | 101 / 2 |
| DECIMER | 10.54 | 0.00 | 0.89 | 42.54 |
| MolScribe | 8.39 | 0.00 | 0.00 | 16.75 |
| MolNexTR | 5.85 | 0.00 | 0.00 | 6.32 |
| Img2Mol | 0.00 | 0.00 | 0.00 | 16.32 |
| MolGrapher | 0.00 | 0.00 | 0.00 | 0.00 |
| MolSight | 14.53 | 0.00 | 0.00 | 17.37 |
| Baseline | 0.02 | 0.00 | 0.00 | 0.00 |
| **ChemRad-OCSR** | **81.35** | **42.50** | **8.93** | **50.96** |

ChemRad-OCSR achieves the highest macro-averaged canonical exact accuracy among the evaluated models in all four groups. ChemRad-OCSR achieves its lowest macro-averaged canonical exact accuracy on structures with an explicit radiometal label (8.93%). It achieves 42.50% on metal-containing structures with radionuclide labels only on nonmetal atoms and 81.35% on radionuclide-labeled structures without metal atoms. The latter average gives equal weight to all four datasets, including one that contributes a single correctly recognized record. The results identify structures with explicit radiometal labels as a priority for improving full-structure recognition. Differences in dataset composition and sample counts limit what can be attributed to radiometal labeling alone.

## 4.4 Ablation Study

Both branches start from a common initialization. Within the specified training range, each branch’s best observed checkpoint is selected by the equal-weight macro-average of five historical evaluations using 256-token decoding. After the checkpoints are fixed, both are reevaluated with 384-token greedy decoding using the same 17 fixed manifests, without selecting maxima separately for individual datasets. The selected CE c44000 and RGSP c55000 have different actual training step counts; this section compares each branch’s best observed performance.

**Table 13. Best observed CE and RGSP checkpoints on ten general datasets**

| Dataset | CE Correct/Total | CE Exact (%) | CE Valid (%) | CE Tanimoto | CE + RGSP Correct/Total | CE + RGSP Exact (%) | CE + RGSP Valid (%) | CE + RGSP Tanimoto | ΔExact (pp) |
|---|---|---|---|---|---|---|---|---|---|
| Indigo | 3823/5704 | 67.02 | 98.37 | 0.8944 | 3974/5704 | 69.67 | 97.90 | 0.9001 | +2.65 |
| ChemDraw | 4904/5704 | 85.97 | 98.44 | 0.9745 | 4954/5704 | 86.85 | 98.42 | 0.9777 | +0.88 |
| RDKit | 3469/5704 | 60.82 | 90.87 | 0.8952 | 3489/5704 | 61.17 | 90.18 | 0.8986 | +0.35 |
| ACS | 155/331 | 46.83 | 96.37 | 0.8228 | 154/331 | 46.53 | 96.68 | 0.8309 | −0.30 |
| CLEF | 803/991 | 81.03 | 98.89 | 0.9837 | 848/991 | 85.57 | 99.29 | 0.9851 | +4.54 |
| JPO | 336/449 | 74.83 | 97.55 | 0.9205 | 340/449 | 75.72 | 98.00 | 0.9303 | +0.89 |
| USPTO | 5047/5668 | 89.04 | 99.68 | 0.9855 | 5080/5668 | 89.63 | 99.74 | 0.9855 | +0.58 |
| UOB | 4056/4972 | 81.58 | 99.86 | 0.9253 | 4004/4972 | 80.53 | 99.64 | 0.9248 | −1.05 |
| Staker | 7106/22796 | 31.17 | 88.55 | 0.6903 | 6543/22796 | 28.70 | 86.13 | 0.6763 | −2.47 |
| Wild | 864/4821 | 17.92 | 91.08 | 0.8319 | 898/4821 | 18.63 | 91.54 | 0.8313 | +0.71 |

Here, $n$ denotes the number of evaluation samples in each dataset, consistent with Table 13. Canonical Exact is the percentage of predictions that match the reference after canonicalization. Cross-dataset summaries are calculated using the equal-weight macro-average defined. Valid is the percentage of predictions that can be parsed as valid SMILES. Mean Tanimoto similarity is calculated over pairs for which both the reference and prediction can be parsed.

RGSP exceeds CE on seven of the ten general datasets, increasing macro-averaged Exact from 63.62% to 64.30%, a gain of 0.68 percentage points. CLEF and Indigo improve by 4.54 and 2.65 percentage points, respectively, indicating improved recognition on most general datasets after adding symbol penalties. Performance nevertheless declines on three datasets, including a 2.47-point decline on Staker. General recognition gains are therefore modest and distribution-dependent rather than universal.

**Table 14. Results for the best observed CE and RGSP checkpoints on three radiochemistry-related evaluation sets**

| Dataset | CE Correct/total | CE Exact (%) | CE Valid (%) | CE Tanimoto | RGSP Correct/total | RGSP Exact (%) | RGSP Valid (%) | RGSP Tanimoto | ΔExact (pp) |
| --- | --- | --- | --- | --- | --- | --- | --- | --- | --- |
| Radiochemical95 (n = 95) | 29/95 | 30.53 | 77.89 | 0.8426 | 35/95 | 36.84 | 77.89 | 0.8765 | +6.32 |
| ChemDraw100 (n = 100) | 74/100 | 74.00 | 99.00 | 0.9359 | 78/100 | 78.00 | 98.00 | 0.9389 | +4.00 |
| Combined set (n = 3704) | 325/3704 | 8.77 | 87.07 | 0.7065 | 433/3704 | 11.69 | 86.47 | 0.7227 | +2.92 |

Table 14 reports results for Radiochemical95, ChemDraw100, and the combined set of 3,704 unique structures. The combined set is constructed using the same source order and deduplication procedure for both CE and RGSP. Supplementary evaluation results are provided in Appendix A.

RGSP improves Canonical Exact on all three evaluation sets, exceeding CE by 6.32 percentage points on Radiochemical95, 4.00 on ChemDraw100, and 2.92 on the combined set. The equal-weight macro-average increases from 37.77% to 42.18%, a gain of 4.41 percentage points. On the combined set, correct predictions increase from 325 to 433, a net gain of 108. Validity decreases slightly from 87.07% to 86.47%, while mean Tanimoto similarity increases from 0.7065 to 0.7227. These improvements are larger and more consistent than those observed across the general OCSR datasets. The original SMILES >100 component remains challenging, with both checkpoints obtaining zero Canonical Exact.

Symbol-error analysis uses the free-generation predictions from the original 17 fixed evaluation manifests. This diagnostic retains its original dataset groups and macro-averaging units. The dynamically constrained group comprises component separators, atomic chirality markers, multicharacter ring numbers, and isotope labels covered by the feedback configuration. Category membership follows the scope of the feedback mechanism, including categories assigned zero weight in a particular configuration. The comparison group comprises branches, explicit bond types, bracketed atoms, formal charges, and double-bond direction markers. The broader ring-closure category overlaps with multicharacter ring numbering and is therefore reported individually in Appendix B.

To examine whether error reductions are concentrated in categories covered by RGSP, symbols are divided into dynamically constrained targets and other main categories. Dynamic targets comprise component separators, atom chirality markers, multicharacter ring numbers, and isotope labels. Other main categories comprise branches, explicit bond types, bracketed atoms, formal charges, and double-bond direction markers.

Group membership follows the scope of the feedback mechanism, including categories assigned zero weight in a particular configuration. The symbols and their roles are listed below.

**Table 15. Macro-averaged symbol overgeneration and omission rates (%)**

| | | **General (10)** | | **Specialized (4)** | | **All (17)** | |
|---|---|---|---|---|---|---|---|
| **Metric** | **Model** | **Dynamic targets (4)** | **Other categories (5)** | **Dynamic targets (4)** | **Other categories (5)** | **Dynamic targets (4)** | **Other categories (5)** |
| Overgeneration | CE | 1.48 | **6.69** | 3.65 | **4.65** | 2.31 | **6.13** |
| | RGSP | **1.36** | 6.72 | **2.66** | 5.11 | **2.05** | 6.36 |
| | Δ pp | −0.12 | +0.03 | −0.98 | +0.47 | −0.26 | +0.24 |
| Omission | CE | 25.15 | **15.16** | 36.81 | **11.52** | 26.17 | **15.46** |
| | RGSP | **24.76** | 15.29 | **30.85** | 12.84 | **23.97** | 15.84 |
| | Δ pp | −0.39 | +0.12 | −5.96 | +1.32 | −2.20 | +0.39 |

Note: Lower error rates are better. Δ = RGSP − CE, in percentage points. Differences are calculated before rounding. Bold indicates the lower CE or RGSP error rate for each scope and symbol group. Both checkpoints use identical manifests and 384-token greedy decoding.

The broader ring-closure category overlaps with multicharacter ring numbering and is reported separately in Appendix B. Isotope-label presence measures whether such notation is generated; exact nuclide identity requires a separate diagnostic. Table 15 shows that RGSP reduces both error rates for dynamic targets across the general and specialized scopes and across all 17 manifests. On the specialized sets, overgeneration decreases from 3.65% to 2.66%, and omission from 36.81% to 30.85%. Across all manifests, the corresponding rates decrease from 2.31% to 2.05% and from 26.17% to 23.97%. Both rates increase for the other main categories. The observed improvements are therefore concentrated in the categories covered by dynamic feedback.Individual symbols can still regress, and omission estimates for rare positive categories can be sensitive to a small number of samples. These diagnostics measure category presence, while symbol counts, positions, nuclide identities, and complete connectivity require additional evaluation. The checkpoints also differ in training step count, which limits attribution of the changes to the penalty alone. Per-symbol results, normalization sensitivity, and specialized-property diagnostics are reported in Appendix B; fractions of samples with at least one error are provided in Appendix B.5. Table 16 defines the symbol groups.

**Table 16. Symbol Categories and Interpretation**

| **Group** | **Category and symbols** | **Interpretation** |
|---|---|---|
| Dynamic target | Component separator . | Separates disconnected components. |
| Dynamic target | Atom chirality @, @@ | Specifies local chirality relative to SMILES neighbor order. |
| Dynamic target | Multicharacter ring number %nn | Introduces a two-digit ring-closure label. |
| Dynamic target | Isotope label [mass number + element] | Specifies an isotope, for example [18F]. |
| Other category | Branches (, ) | Indicates branches and their attachment positions. |
| Other category | Explicit bond types =, #, :, ~ | Indicates explicit bond notation; the diagnostic also includes the ~ bond extension used in the implementation. |
| Other category | Bracketed atoms [, ] | Encloses atom specifications and their attributes. |
| Other category | Formal charges +, − | Indicates formal charge within bracketed atom notation. |

| Group | Category and symbols | Interpretation |
| --- | --- | --- |
| Other category | Double-bond directions /, \ | Indicates adjacent bond directions used to encode double-bond stereochemistry. |

## 4.5 General Capabilities and Multi-Turn Switching with a Domain Adapter

We evaluate two ways of using the ChemRad adapter with the same Qwen backbone. The first tests whether disabling LoRA restores the behavior of the original model on nonchemical tasks. The second tests whether activated LoRA (aLoRA) supports switching between general question answering and molecular structure recognition within a single conversation.

LoRA [31] stores the specialist parameter updates separately from the frozen Qwen backbone. We compare three inference configurations: the official Qwen3-VL-4B-Instruct baseline, ChemRad-OCSR with its LoRA adapter enabled, and the same loaded ChemRad-OCSR model with the adapter disabled. The inference configuration is selected explicitly for each run.

Before inference, we fix a subset of 320 examples using seed 20261013. The subset comprises 100 BoolQ validation examples [32], balanced between yes and no answers, 120 MMStar examples [33], with 20 from each of its six capability categories, and 100 OCRBench examples [34], with 10 from each of its ten question types. All three configurations use the same examples, task prompts, original chat template, and greedy decoding with at most 256 new tokens. Image inputs use pixel bounds of 784 and 262,144. BoolQ requires a yes/no answer, MMStar a single option letter, and OCRBench a word or phrase scored by normalized reference-answer containment. Malformed responses count as incorrect. For each benchmark, we calculate accuracy within each sampled category and average the category scores equally. Table 17 compares the three configurations.

**Table 17. Category-macro-averaged accuracy with the domain adapter enabled and disabled (%)**

| Benchmark | n | Official Qwen | LoRA on | LoRA off | Identical outputs, LoRA off vs. official Qwen |
| --- | --- | --- | --- | --- | --- |
| BoolQ | 100 | 88.00 | 0.00 | 88.00 | 100/100 |
| MMStar | 120 | 54.17 | 0.00 | 54.17 | 120/120 |
| OCRBench | 100 | 85.00 | 0.00 | 85.00 | 100/100 |

With the adapter enabled, all three benchmarks score 0.00% under the specified prompts and scoring rules. Many responses contain repetitive molecular strings in place of the requested answers. Disabling the adapter restores the official baseline scores on all three benchmarks, with exact agreement between the complete generated responses on all 320 examples. These scores describe the sampled subsets. The balanced sampling makes subset accuracy numerically equal to the category macro-average, and the OCRBench subset differs in composition from the full benchmark.

We also check reversibility on one fixed example per benchmark by enabling, disabling, and re-enabling the adapter in the same process. In all three checks, the next-token logits with the adapter disabled exactly match those of the base model before adapter loading, and re-enabling the adapter reproduces the earlier specialist response. The general-task behavior observed here is recovered by selecting the base-model mode.

We evaluate aLoRA in a four-turn workflow using the same 200 molecular structure images under two routing conditions. Each conversation begins with a BoolQ question, proceeds to an Image-to-SMILES request, returns to the question-answering task, and ends with a request to reproduce the earlier response to the molecular image. Under oracle routing, the specialist route is assigned explicitly to the image turn. Under automatic routing, the system decides whether to activate aLoRA. We use an additional 200 nonchemical images to measure false activation under automatic routing. The specialist turn uses beam search with a beam width of four. Table 18 reports the multi-turn results.

**Table 18. Multi-turn performance with oracle and automatic routing on the same 200 molecular images**

| Metric | Oracle routing | Automatic routing |
| --- | --- | --- |
| Canonical exact match | 61.00% (122/200) | 59.50% (119/200) |
| SMILES validity | 96.50% (193/200) | 93.00% (186/200) |
| BoolQ macro-accuracy before recognition | 88.00% | 88.00% |
| BoolQ macro-accuracy after recognition | 88.00% | 88.00% |
| Exact reproduction of the earlier image response | 95.50% (191/200) | 95.50% (191/200) |
| Success on all four turns | 53.00% (106/200) | 51.50% (103/200) |
| Specialist activation on molecular images | 200/200 | 192/200 |
| Mean reused text prefix tokens per image turn | 171.34 | 163.92 |

Automatic routing activated aLoRA on 192 of the 200 molecular images, missed eight activations, and produced zero false activations on the 200 nonchemical probes. For all 192 correctly routed images, the recognition response matched the oracle response exactly. Across all 200 molecular images, automatic routing reduced canonical exact-match accuracy by 1.50 percentage points relative to oracle routing. Both configurations achieved 88.00% BoolQ macro-accuracy before and after the image turn. The response reproduction metric measures whether the model can repeat its own earlier output. The four-turn success metric additionally requires the molecular prediction to match the reference and both BoolQ responses to be correct. The cached key and value states of the text-only conversation prefix passed the integrity check on every recorded reuse. This check verifies reuse of the shared prefix. End-to-end latency was outside the scope of this evaluation.

# 5 Discussion

ChemRad-OCSR shows that multistage domain adaptation can equip a general vision-language model with radiochemical structure recognition capabilities. The final model achieves the highest canonical exact-match accuracy among the compared methods on all four specialized test sets. It correctly recognizes 2,019 of the 2,746 structures in the independent additional test set, reaching 73.53% accuracy. It also remains competitive on several general OCSR datasets, including CLEF, JPO, and Wild, while trailing some dedicated models on Staker and RDKit. Structural stratification clarifies the scope of these gains. On the specialized sets, macro-averaged exact-match accuracy is 88.17% for short SMILES, 76.07% for medium-length SMILES, and 11.91% for long SMILES. ChemRad-OCSR outperforms the compared external methods in all three groups, although long sequences remain difficult across both specialized and general datasets. Exact-match accuracy is 14.75% for structures containing both an explicit nuclide label and a metal. Charged, stereochemically labeled, and multicomponent structures also remain challenging. These results identify difficult combinations of structural attributes, sequence lengths, and image sources. Comparison of the selected CE and RGSP checkpoints shows more consistent gains on specialized datasets. RGSP improves exact-match accuracy on all four specialized sets, raising the macro-average from 29.64% to 33.52%, with a net gain of 97 correct predictions on the additional 2,746-structure set. On the general benchmarks, RGSP improves seven of the ten results and raises the macro-average from 63.62% to 64.30%. The three long-sequence sets improve by 0.67 percentage points on average, with zero exact matches for both checkpoints on the longest set.

The symbol analysis shows where the gains are concentrated. Across all 17 datasets, the macro-averaged overgeneration and omission rates for categories covered by the dynamic constraints decrease from 2.31% to 2.05% and from 26.17% to 23.97%, respectively. On the four specialized sets, these rates decrease from 3.65% to 2.66% and from 36.81% to 30.85%. Some individual symbols and other categories show higher error rates, and SMILES validity does not consistently improve. Mixed replay and symbol penalties address different parts of training. Replay maintains exposure to general data during domain adaptation, while RGSP targets errors in symbol generation. The exploratory data-ratio experiments in Appendix C provide limited evidence about the independent contribution of replay, and the final model scores reflect the full training process.

The domain adapter also supports two deployment modes on the same backbone. Enabling it substantially reduces performance on the sampled nonchemical tasks, while disabling it reproduces the official Qwen model’s responses on all 320 examples. In the multi-turn evaluation, aLoRA activates the specialist adapter for the molecular image request, reuses the cached key and value states of the preceding text-only dialogue, and allows the conversation to return to general question answering. On the same 200 molecular images, canonical exact-match accuracy is 59.50% with automatic routing and 61.00% with oracle routing. BoolQ macro-accuracy is 88.00% both before and after the recognition turn in both configurations. Automatic routing misses eight molecular images and produces zero false activations on the 200 nonchemical routing probes. These results demonstrate that a single conversation can move between molecular recognition and general question answering while reusing its shared text prefix. ChemRad-OCSR thus combines radiochemical structure recognition with a switchable deployment design for general interaction. Long sequences, metal-related connectivity, and the accurate recovery of key structural attributes remain priorities for improving recognition.

ChemRad-OCSR remains limited in recognizing very long structures, metal-related connectivity, and complex combinations of structural attributes. Some specialized subsets are small, limiting the generalizability of their results. The routing and cache-reuse evaluation covers a limited set of images and dialogue patterns and does not establish an overall latency advantage. Future work will expand evaluation across image sources and dialogue scenarios, improve recognition of difficult structures and routing robustness, and examine training-objective effects and end-to-end inference costs under controlled conditions.

# List of abbreviations

aLoRA, activated low-rank adaptation; CE, cross-entropy; FNR, false-negative rate; FPR, false-positive rate; KV, key–value; LLM, large language model; LoRA, low-rank adaptation; OCSR, optical chemical structure recognition; RBB, ring, branch and bond; RGSP, reference-guided symbol penalties; SMILES, simplified molecular-input line-entry system; UL, unlikelihood; VLM, vision–language model.

# Declarations

# Availability of data and materials

**The ChemRad-OCSR LoRA adapter weights are available at:**

https://huggingface.co/DUTAOZHANG/ChemRad-OCSR

**The inference, routing, and demo code is available at:**

https://github.com/zh19980811/ChemRad-OCSR

**The evaluation code is available at:**

https://github.com/zh19980811/chemrad-evaluation

**The training dataset is available at:**

https://huggingface.co/datasets/DUTAOZHANG/ChemRad-OCSR-Training

**The evaluation benchmark is available at:**

https://huggingface.co/datasets/DUTAOZHANG/ChemRad-Benchmark

**An interactive demo is hosted on ModelScope:**

**https://www.modelscope.cn/studios/zhangdutao/ChemRad-OCSR**

## Authors’ contributions

Dutao Zhang led the research and carried out most of the study.

Tiantao Liu contributed figures and checked the chelator training and test data.

Xinke Zhan, Tian Liao and Jiahui Xu reconstructed 100 molecular structure images from the radiochemistry source materials.

Tian Liao also checked the first batch of data.

Shirley W. I. Siu and Kuangyu Shi contributed the initial radiopharmaceutical concept.

Shirley W. I. Siu reviewed the manuscript and Inspection work.

## Acknowledgements

Not applicable.

# Appendix A Complete Metrics for Current Models

Tables 19–33 give the dataset-level scores and property diagnostics.

### Table 19. Radiochemical95 (n = 95)

| Model | Canonical Exact correct/total | Canonical Exact | Valid | Avg Tanimoto |
| --- | --- | --- | --- | --- |
| ChemRad-OCSR (final model) | **56/95** | **58.95%** | 91.58% | 0.8897 |
| MolSight | 43/**95** | 45.26% | 81.05% | **0.9289** |
| MolScribe | 25/**95** | 26.32% | 77.89% | 0.8824 |
| DECIMER | 23/95 | 24.21% | 82.11% | 0.8550 |
| MolNexTR | 17/95 | 17.89% | 80.00% | 0.8124 |
| MolGrapher | 0/95 | 0.00% | 80.00% | 0.7731 |
| Img2Mol (local) | 0/95 | 0.00% | **97.89%** | 0.5167 |
| Baseline | 0/95 | 0.00% | 0.00% | 0.0000 |

Canonical Exact is the number of complete matches divided by 95 for every model. Structural stratification used 87 of these records (Figure 3B in the main text).

### Table 20. ACS

| Model | Canonical Exact correct/total | Canonical Exact | Valid | Avg Tanimoto |
| --- | --- | --- | --- | --- |
| MolScribe | **204/331** | **61.63%** | 97.28% | 0.9303 |
| MolSight | 186/331 | 56.19% | 97.58% | **0.9337** |
| ChemRad-OCSR (final model) | 175/331 | 52.87% | 97.58% | 0.8650 |
| MolNexTR | 172/331 | 51.96% | 96.98% | 0.8422 |
| MolGrapher | 123/331 | 37.16% | 96.37% | 0.7462 |
| DECIMER | 98/331 | 29.61% | 82.18% | 0.7594 |
| Img2Mol (local) | 68/331 | 20.54% | **98.79%** | 0.5908 |
| Baseline | 2/331 | 0.60% | 5.14% | 0.3648 |

Data protocol: candidate-pool audit of 20260927. Results are taken from the existing workbook; results with different denominators are not assumed to use the same frozen manifest.

### Table 21. JPO

| Model | Canonical Exact correct/total | Canonical Exact | Valid | Avg Tanimoto |
| --- | --- | --- | --- | --- |
| ChemRad-OCSR (final model) | **356/449** | **79.29%** | **99.33%** | 0.9421 |
| MolScribe | 345/449 | 76.84% | 96.66% | 0.9287 |
| MolSight | 331/449 | 73.72% | 96.66% | **0.9437** |
| DECIMER | 322/449 | 71.71% | 97.77% | 0.9001 |
| MolGrapher | 274/449 | 61.02% | 96.44% | 0.8591 |
| MolNexTR | 238/449 | 53.01% | 86.19% | 0.7774 |
| Img2Mol (local) | 161/449 | 35.86% | 95.77% | 0.6963 |
| Baseline | 3/449 | 0.67% | 4.68% | 0.4048 |

Data protocol: candidate-pool audit of 20260927. Results are taken from the existing workbook; results with different denominators are not assumed to use the same frozen manifest.

## Table 22. CLEF

| Model | Canonical Exact correct/total | Canonical Exact | Valid | Avg Tanimoto |
| --- | --- | --- | --- | --- |
| ChemRad-OCSR (final model) | **867/991** | **87.49%** | **99.19%** | 0.9893 |
| MolSight | 809/991 | 81.63% | 98.39% | **0.9940** |
| MolScribe | 791/991 | 79.82% | 98.49% | 0.9934 |
| DECIMER | 708/991 | 71.44% | 87.99% | 0.9715 |
| MolNexTR | 699/991 | 70.53% | 97.78% | 0.9593 |
| MolGrapher | 481/991 | 48.54% | 98.69% | 0.9318 |
| Img2Mol (local) | 165/991 | 16.65% | 98.28% | 0.7303 |
| Baseline | 5/991 | 0.50% | 1.72% | 0.5292 |

Data protocol: candidate-pool audit of 20260927. Results are taken from the existing workbook; results with different denominators are not assumed to use the same frozen manifest.

## Table 23. ChemDraw5704

| Model | Canonical Exact correct/total | Canonical Exact | Valid | Avg Tanimoto |
| --- | --- | --- | --- | --- |
| DECIMER | **5386/5704** | **94.42%** | **99.89%** | 0.9952 |
| ChemRad-OCSR (final model) | 5361/5704 | 93.99% | 99.54% | 0.9893 |
| MolScribe | 5317/5704 | 93.22% | 97.72% | 0.9912 |
| MolSight | 5288/5719 | 92.46% | 99.46% | **0.9954** |
| MolNexTR | 4974/5704 | 87.20% | 95.49% | 0.9772 |
| MolGrapher | 3990/5704 | 69.95% | 99.21% | 0.9830 |
| Img2Mol (local) | 2453/5704 | 43.00% | 98.21% | 0.8192 |
| Baseline | 14/5704 | 0.25% | 2.59% | 0.4518 |

Data protocol: candidate-pool audit of 20260927. Results are taken from the existing workbook; results with different denominators are not assumed to use the same frozen manifest.

## Table 24. USPTO

| Model | Canonical Exact correct/total | Canonical Exact | Valid | Avg Tanimoto |
| --- | --- | --- | --- | --- |
| MolScribe | **5265/5668** | **92.89%** | 99.01% | **0.9930** |
| MolSight | 5209/5668 | 91.90% | 99.33% | 0.9912 |
| ChemRad-OCSR (final model) | 5075/5668 | 89.54% | **99.77%** | 0.9851 |
| MolNexTR | 4488/5668 | 79.18% | 97.85% | 0.9317 |
| MolGrapher | 3591/5668 | 63.36% | 99.03% | 0.9469 |
| DECIMER | 3227/5668 | 56.93% | 97.94% | 0.8834 |
| Img2Mol (local) | 1418/5668 | 25.02% | 97.48% | 0.6780 |
| Baseline | 4/5668 | 0.07% | 1.52% | 0.4332 |

Data protocol: candidate-pool audit of 20260927. Results are taken from the existing workbook; results with different denominators are not assumed to use the same frozen manifest.

## Table 25. Indigo5704

| Model | Canonical Exact correct/total | Canonical Exact | Valid | Avg Tanimoto |
| --- | --- | --- | --- | --- |
| MolScribe | **5498/5704** | **96.39%** | 99.35% | 0.9977 |
| DECIMER | 5469/5704 | 95.88% | **100.00%** | **0.9981** |
| MolSight | 5379/5719 | 94.05% | 99.99% | 0.9975 |
| ChemRad-OCSR (final model) | 5175/5704 | 90.73% | 99.70% | 0.9898 |
| MolNexTR | 5136/5704 | 90.04% | 97.56% | 0.9742 |
| MolGrapher | 3981/5704 | 69.79% | 99.40% | 0.9820 |
| Img2Mol (local) | 3143/5704 | 55.10% | 99.25% | 0.8904 |
| Baseline | 27/5704 | 0.47% | 15.15% | 0.3695 |

Data protocol: candidate-pool audit of 20260927. Results are taken from the existing workbook; results with different denominators are not assumed to use the same frozen manifest.

## Table 26. UOB

| Model | Canonical Exact correct/total | Canonical Exact | Valid | Avg Tanimoto |
| --- | --- | --- | --- | --- |
| MolScribe | **4291/4972** | **86.30%** | 99.86% | 0.9449 |
| MolSight | 4278/4972 | 86.04% | 99.84% | 0.9447 |
| DECIMER | 4267/4972 | 85.82% | **100.00%** | **0.9462** |
| MolGrapher | 4169/4972 | 83.85% | 99.12% | 0.9311 |
| MolNexTR | 4084/4972 | 82.14% | 99.09% | 0.9267 |
| ChemRad-OCSR (final model) | 4010/4972 | 80.65% | 99.74% | 0.9309 |
| Img2Mol (local) | 3373/4972 | 67.84% | 99.26% | 0.8505 |
| Baseline | 47/4972 | 0.95% | 13.58% | 0.3561 |

Data protocol: candidate-pool audit of 20260927. Results are taken from the existing workbook; results with different denominators are not assumed to use the same frozen manifest.

## Table 27. Staker

| Model | Canonical Exact correct/total | Canonical Exact | Valid | Avg Tanimoto |
| --- | --- | --- | --- | --- |
| MolScribe | **19312/22796** | **84.72%** | 97.91% | **0.9859** |
| MolSight | 18851/22796 | 82.69% | 97.88% | 0.9598 |
| MolNexTR | 18429/22796 | 80.84% | 97.91% | 0.9627 |
| DECIMER | 14343/22796 | 62.92% | 89.93% | 0.8985 |
| ChemRad-OCSR (final model) | 11805/22796 | 51.79% | 94.51% | 0.8131 |
| Img2Mol (local) | 4916/22796 | 21.57% | **99.25%** | 0.5845 |
| Baseline | 107/22796 | 0.47% | 31.90% | 0.2792 |
| MolGrapher | 20/22796 | 0.09% | 90.28% | 0.0892 |

Data protocol: candidate-pool audit of 20260927. Results are taken from the existing workbook; results with different denominators are not assumed to use the same frozen manifest.

## Table 28. RDKit5704

| Model | Canonical Exact correct/total | Canonical Exact | Valid | Avg Tanimoto |
| --- | --- | --- | --- | --- |
| MolSight | **5141/5704** | **90.13%** | 99.23% | **0.9936** |
| DECIMER | 5070/5704 | 88.88% | **99.96%** | 0.9860 |
| MolNexTR | 4358/5704 | 76.40% | 95.81% | 0.9682 |
| ChemRad-OCSR (final model) | 4181/5704 | 73.30% | 94.67% | 0.9542 |
| MolScribe | 3979/5704 | 69.76% | 98.05% | 0.9919 |
| Img2Mol (local) | 2499/5704 | 43.81% | 98.63% | 0.8288 |
| MolGrapher | 1572/5704 | 27.56% | 93.08% | 0.6702 |
| Baseline | 38/5704 | 0.67% | 9.12% | 0.4544 |

Data protocol: candidate-pool audit of 20260927. Results are taken from the existing workbook; results with different denominators are not assumed to use the same frozen manifest.

## Table 29. Chelator100

| Model | Canonical correct/total | Canonical Exact | Valid | Avg Tanimoto |
| --- | --- | --- | --- | --- |
| ChemRad-OCSR (final model) | **83/100** | **83.00%** | 97.00% | **0.9772** |
| DECIMER | 65/100 | 65.00% | 97.00% | 0.9036 |
| MolSight | 33/100 | 33.00% | 92.00% | 0.6633 |
| Img2Mol (local) | 31/100 | 31.00% | **100.00%** | 0.5796 |
| MolScribe | 16/100 | 16.00% | 58.00% | 0.5462 |
| MolNexTR | 12/100 | 12.00% | 45.00% | 0.7156 |
| MolGrapher | 0/100 | 0.00% | 0.00% | 0.0000 |
| Baseline | 0/100 | 0.00% | 4.00% | 0.2287 |

Data protocol: original small supplementary set. Results are taken from the existing workbook; results with different denominators are not assumed to use the same frozen manifest.

## Table 30. Combined radiochemical and long-SMILES evaluation

| Model | Canonical correct/total | Canonical Exact | Valid | Avg Tanimoto |
| --- | --- | --- | --- | --- |
| **ChemRad-OCSR (final model)** | **2553/3946** | **64.70%** | **94.70%** | **0.8846** |
| DECIMER | 611/3946 | 15.48% | 96.78% | 0.8017 |
| MolScribe | 219/3946 | 5.55% | 82.34% | 0.7545 |
| MolNexTR | 160/3946 | 4.05% | 88.77% | 0.5940 |
| MolGrapher | 60/3946 | 1.52% | 90.29% | 0.5809 |
| Img2Mol (local) | 35/3946 | 0.89% | 97.92% | 0.5571 |
| MolSight | 6/3946 | 0.15% | 80.49% | 0.3919 |
| Baseline | 2/3946 | 0.05% | 5.25% | 0.3606 |

### Table 31. MolRecBench-Wild

| Model | Canonical Exact correct/total | Canonical Exact | Valid | Avg Tanimoto |
| --- | --- | --- | --- | --- |
| ChemRad-OCSR (final model) | **988/4821** | **20.49%** | 92.95% | 0.8520 |
| MolScribe | 914/4821 | 18.96% | 88.03% | **0.8692** |
| MolNexTR | 844/4821 | 17.51% | 86.43% | 0.7985 |
| DECIMER | 703/4821 | 14.58% | 77.04% | 0.7963 |
| MolGrapher | 575/4821 | 11.93% | 86.56% | 0.6340 |
| Img2Mol (local) | 459/4821 | 9.52% | **97.53%** | 0.5804 |
| MolSight | 335/4821 | 6.95% | 76.39% | 0.4957 |
| Baseline | 57/4821 | 1.18% | 4.44% | 0.5696 |

Data protocol: candidate-pool audit of 20260927. Results are taken from the existing workbook; results with different denominators are not assumed to use the same frozen manifest.

### Table 32. Raw error counts for key properties

| Property subset | Isotope label present | Isotope label present | Formal charge present | Formal charge present | Stereo label present | Stereo label present |
| --- | --- | --- | --- | --- | --- | --- |
| **n** | 3135 | 3135 | 326 | 326 | 1242 | 1242 |
| **Model** | Baseline | Final model | Baseline | Final model | Baseline | Final model |
| **Number of complete Exact matches** | 2 | 2306 | 0 | 206 | 0 | 715 |
| **Invalid prediction count** | 2942 | 94 | 318 | 22 | 1204 | 54 |
| **Number of property-composition errors among valid predictions** | 178 | 251 | 6 | 54 | N/A | N/A |
| **Errors matching only after property removal** | 31 | 77 | N/A | N/A | 1 | 108 |

Table 32 retains raw key-property counts from before the aggregation change, based on 3233 within-dataset deduplicated records from four specialized sets. Both deduplication protocols retain the same records within this specialized scope. The equal-weight macro-averages of dataset-specific fractions in Table 33 cannot be reproduced by taking ratios of the pooled counts in Table 32.

### Table 33. Macro-averaged key-property recognition and error fractions for Baseline and the final model (%)

| Property subset<br>n / K | Isotope label present<br>3135 / 4 | Isotope label present<br>3135 / 4 | Formal charge present<br>326 / 4 | Formal charge present<br>326 / 4 | Stereo label present<br>1242 / 4 | Stereo label present<br>1242 / 4 |
| --- | --- | --- | --- | --- | --- | --- |
| **Model** | Baseline | Final model | Baseline | Final model | Baseline | Final model |

| Property subset<br>n / K | Isotope label present<br>3135 / 4 | Isotope label present<br>3135 / 4 | Formal charge present<br>326 / 4 | Formal charge present<br>326 / 4 | Stereo label present<br>1242 / 4 | Stereo label present<br>1242 / 4 |
| --- | --- | --- | --- | --- | --- | --- |
| **Complete Exact macro-average (%)** | 0.02 | **63.81** | 0.00 | **60.27** | 0.00 | **54.12** |
| **Invalid-prediction macro-average (%)** | 97.50 | **2.12** | 99.23 | **7.85** | 98.44 | **6.10** |
| **Parseable with incorrect property composition (%)** | 2.36 | 5.65 | 0.58 | 17.31 | N/A | N/A |
| **Match only after property removal (%)** | 0.28 | 1.97 | N/A | N/A | 0.02 | 10.65 |

All metrics are averaged with equal weights across participating datasets, with all samples in each corresponding property subset as the denominator. Bold type marks only higher complete Exact rates and lower invalid-prediction fractions within the same subset. Baseline’s many invalid outputs reduce the parseable predictions eligible for property-error counts, so lower fractions of property errors cannot be interpreted as better property recognition. Match only after property removal requires an original mismatch that becomes an exact match after removing the corresponding property from both structures. Charges are not simply removed. Error columns may overlap and cannot be summed.

# Appendix B CE and RGSP Symbol and Specialized-Property Diagnostics

## B.1 Statistical Protocol and Scope

All cross-dataset results are equal-weight dataset macro-averages. Rates are first calculated within each dataset. Datasets with a zero applicable denominator are marked NA and excluded from averaging. Ratios of pooled support counts cannot replace macro-averages.

The string-level summary in Appendix B.5 covers 11 categories: the original nine plus wildcard atoms and coordination-direction symbols. Each sample is checked for at least one category absent from the reference but present in the prediction (overgeneration), or present in the reference but absent from the prediction (omission). Counts are divided by the full scoring count of the dataset. Overlapping categories are counted only once per sample.

For each symbol, FPR is FP divided by the number of reference-negative samples, and FNR is FN divided by the number of reference-positive samples. Their denominators therefore differ from the summary fractions of samples with at least one error.

Raw symbol auditing includes invalid outputs. Empty outputs cannot produce additions but may produce omissions. Equivalent valid SMILES can differ in branches, ring numbering, and direction symbols; string differences therefore do not directly establish chemical errors.

The key-property summary in Appendix B.5 and individual addition/omission metrics use paired subsets in which the reference and both CE and RGSP predictions are parseable. Element–isotope, charge, and local-environment multisets are compared. An addition means any extra predicted entry; an omission means a reference entry is not recovered. Both use the dataset’s jointly parseable count as the denominator. An incorrect nuclide may count as both an addition and an omission.

Specialized-property analysis also reports recovery failure among property-positive samples in the full parseable-reference set. An invalid prediction or any mismatch in the property multiset counts as failure. Invalid predictions are not excluded without being accounted for, and common-subset diagnostics do not replace full-manifest scores.

Nuclide identity uses multisets of elements and integer mass numbers, metal identity uses multisets of metal elements, and charge identity uses multisets of charged elements and formal charges. Matching composition does not guarantee correct atomic positions.

First-order neighborhoods use unordered multisets of the central atom’s element, isotope, and charge together with directly neighboring atom properties, bond types, and coordination directions. This is a local-representation diagnostic, not a complete alignment of atomic sites or an assessment of geometry or coordination chemistry.

Chelation-related analysis searches only for Cyclen-type skeletons, TACN-type skeletons, iminodiacetate connection motifs, and hydroxamate connection motifs in the frozen query library. A match does not confirm complete DOTA, NOTA, DTPA, or DFO identity, and a nonmatch does not establish absence of a chelator. Chelator100 cannot be described as a fully confirmed chelator set.

Explicit metal-to-library-skeleton connections count only bonds alreaRGSP recorded in the reference representation between a metal atom and matched library atoms. Connectivity is not inferred from dot separation, spatial proximity, or element co-occurrence.

The original 95/100/300-sample sets are not certified as contamination-free. Long-sequence sets may overlap and are scored independently rather than combined as an independent population. CE44/RGSP55 are retrospectively selected best checkpoints with different training step counts.

In all individual tables, macro-average means equal-weight averaging across datasets. For metric r, $r_macro=(1/K)\Sigma\ r_d$, where K is the number of datasets with a nonzero denominator for that metric. General, specialized, and long-sequence groups contain 10, 4, and 3 datasets, respectively. The All17 summary averages the 17 datasets equally rather than averaging the three groups. A dataset without positive or negative references is excluded from the corresponding FNR or FPR average. Main-text Table 15 first averages applicable categories within each constraint group and then averages datasets equally; it is distinct from the appendix fractions of samples with at least one error.

Chelation-related queries provide reproducible local structure matching [14,24], not manually confirmed full-ligand labels. Cyclen and TACN parent structures correspond to PubChem CIDs 64963 and 188318 [26], respectively; two explicitly delimited connection motifs are also included. Metal elements follow the fixed atomic-number set recorded in the appendix calculations. Metal presence does not automatically establish a radiometal or chelating structure.

Cyclen-type 12-membered tetraaza ring skeleton; SMARTS: [#7]1-[#6]-[#6]-[#7]-[#6]-[#6]-[#7]-[#6]-[#6]-[#7]-[#6]-[#6]-1; source: https://pubchem.ncbi.nlm.nih.gov/compound/64963

TACN-type nine-membered triaza ring skeleton; SMARTS: [#7]1-[#6]-[#6]-[#7]-[#6]-[#6]-[#7]-[#6]-[#6]-1; source: https://pubchem.ncbi.nlm.nih.gov/compound/188318

Iminodiacetate connection motif; SMARTS: [#8]~[#6](=[#8])-[#6]-[#7]-[#6]-[#6](=[#8])~[#8]; definition: two N–CH2–C(=O)–O arms, without assigning complete DTPA identity

Hydroxamate connection motif; SMARTS: [#6](=[#8])-[#7]-[#8]; definition: C(=O)–N–O, without assigning complete DFO identity

## B.2 Per-Symbol Overgeneration and Omission Rates

Each table reports raw-string diagnostics and diagnostics on the jointly parseable canonical-isomeric-SMILES subset. FPR uses reference-negative samples within each dataset, and FNR uses reference-positive samples, followed by macro-averaging over applicable datasets. K−/K+ denote the participating dataset counts for FPR/FNR. A dash denotes no applicable denominator, never zero. Normalization diagnostics assess the effect of equivalent notation and do not replace full-manifest results.

† marks the four categories covered by RGSPnamic feedback, including categories with zero weight in a particular configuration. Categories are not selected by a single nonzero-weight snapshot. Each symbol’s error rate is macro-averaged over its own applicable datasets.

Tables 34–53 report these results by symbol category.

**Table 34. Ring closure**

Digits or %-based ring numbers outside brackets.

| Protocol | Raw | Raw | Raw | Raw | Canonicalized | Canonicalized | Canonicalized | Canonicalized |
| --- | --- | --- | --- | --- | --- | --- | --- | --- |
| **Scope** | **General (10)** | **Specialized (4)** | **Long-sequence (3)** | **All (17)** | **General (10)** | **Specialized (4)** | **Long-sequence (3)** | **All (17)** |
| **CE FPR %** | **2.10** | **0.14** | **0.00** | **1.27** | **0.25** | 0.08 | 0.00 | **0.17** |
| **RGSP FPR %** | 2.22 | 0.21 | 4.17 | 2.09 | 0.49 | 0.08 | 0.00 | 0.31 |
| **Overgeneration reduction Δ pp** | -0.12 | -0.07 | -4.17 | -0.82 | -0.24 | +0.00 | +0.00 | -0.14 |
| **CE FNR %** | 0.45 | **1.08** | 3.83 | 1.19 | 0.39 | **0.53** | 1.21 | 0.57 |
| **RGSP FNR %** | **0.40** | 1.83 | **1.56** | **0.94** | **0.29** | 1.38 | **0.27** | **0.54** |

| **Protocol** | **Raw** | **Raw** | **Raw** | **Raw** | **Canonicalized** | **Canonicalized** | **Canonicalized** | **Canonicalized** |
|---|---|---|---|---|---|---|---|---|
| **Scope** | **General (10)** | **Specialized (4)** | **Long-sequence (3)** | **All (17)** | **General (10)** | **Specialized (4)** | **Long-sequence (3)** | **All (17)** |
| **Omission increase Δ pp** | -0.05 | +0.75 | -2.27 | -0.25 | -0.10 | +0.84 | -0.94 | -0.03 |
| **K−/K+** | 10/10 | 4/4 | 3/3 | 17/17 | 10/10 | 4/4 | 3/3 | 17/17 |

## Table 35. Branches

Parentheses.

| **Protocol** | **Raw** | **Raw** | **Raw** | **Raw** | **Canonicalized** | **Canonicalized** | **Canonicalized** | **Canonicalized** |
|---|---|---|---|---|---|---|---|---|
| **Scope** | **General (10)** | **Specialized (4)** | **Long-sequence (3)** | **All (17)** | **General (10)** | **Specialized (4)** | **Long-sequence (3)** | **All (17)** |
| **CE FPR %** | 13.59 | **1.49** | — | **11.57** | **3.80** | 1.18 | — | **3.19** |
| **RGSP FPR %** | **13.43** | 2.99 | — | 11.69 | 4.08 | 1.18 | — | 3.41 |
| **Overgeneration reduction Δ pp** | +0.16 | -1.49 | — | -0.12 | -0.28 | +0.00 | — | -0.22 |
| **CE FNR %** | **1.23** | **1.11** | **0.33** | **1.04** | **0.55** | **0.17** | 0.00 | **0.36** |
| **RGSP FNR %** | 1.32 | 1.58 | 0.67 | 1.27 | 0.60 | 0.34 | 0.00 | 0.43 |
| **Omission increase Δ pp** | +0.09 | +0.47 | +0.33 | +0.23 | +0.05 | +0.17 | -0.00 | +0.07 |
| **K−/K+** | 10/10 | 2/4 | 0/3 | 12/17 | 10/10 | 3/4 | 0/3 | 13/17 |

## Table 36. Explicit bond symbols

=, #, :, and ~; default single bonds are excluded.

| **Protocol** | **Raw** | **Raw** | **Raw** | **Raw** | **Canonicalized** | **Canonicalized** | **Canonicalized** | **Canonicalized** |
|---|---|---|---|---|---|---|---|---|
| **Scope** | **General (10)** | **Specialized (4)** | **Long-sequence (3)** | **All (17)** | **General (10)** | **Specialized (4)** | **Long-sequence (3)** | **All (17)** |
| **CE FPR %** | 3.38 | 0.50 | 1.96 | 2.45 | 2.18 | **1.14** | 25.00 | 5.96 |
| **RGSP FPR %** | **3.12** | 0.50 | **0.00** | **1.95** | **2.08** | 1.22 | **0.00** | **1.51** |
| **Overgeneration reduction Δ pp** | +0.26 | +0.00 | +1.96 | +0.50 | +0.10 | -0.08 | +25.00 | +4.45 |
| **CE FNR %** | 16.15 | **15.91** | **2.27** | **13.65** | 1.47 | **1.04** | 0.59 | **1.21** |
| **RGSP FNR %** | **15.98** | 16.72 | 2.37 | 13.75 | **1.41** | 2.40 | **0.32** | 1.45 |
| **Omission increase Δ pp** | -0.17 | +0.80 | +0.11 | +0.11 | -0.06 | +1.36 | -0.27 | +0.24 |
| **K−/K+** | 10/10 | 4/4 | 3/3 | 17/17 | 10/10 | 4/4 | 3/3 | 17/17 |

## Table 37. Bracketed atoms

[ or ].

| Protocol | Raw | Raw | Raw | Raw | Canonicalized | Canonicalized | Canonicalized | Canonicalized |
|---|---|---|---|---|---|---|---|---|
| **Scope** | **General (10)** | **Specialized (4)** | **Long-sequence (3)** | **All (17)** | **General (10)** | **Specialized (4)** | **Long-sequence (3)** | **All (17)** |
| **CE FPR %** | **13.25** | 25.00 | **14.47** | **15.06** | **2.45** | 25.00 | **13.67** | **7.70** |
| **RGSP FPR %** | 13.38 | 25.00 | 18.85 | 16.03 | 2.83 | 25.00 | 21.10 | 9.44 |
| **Overgeneration reduction Δ pp** | -0.13 | +0.00 | -4.38 | -0.96 | -0.38 | +0.00 | -7.43 | -1.74 |
| **CE FNR %** | **18.87** | **17.99** | **13.81** | **17.77** | **8.19** | 20.15 | **10.84** | **11.47** |
| **RGSP FNR %** | 19.55 | 18.02 | 16.15 | 18.59 | 9.06 | **18.73** | 12.94 | 12.02 |
| **Omission increase Δ pp** | +0.67 | +0.03 | +2.34 | +0.82 | +0.87 | -1.42 | +2.10 | +0.55 |
| **K−/K+** | 10/10 | 2/4 | 3/3 | 15/17 | 10/10 | 2/4 | 3/3 | 15/17 |

## Table 38. Formal charges

+ or - inside brackets only.

| Protocol | Raw | Raw | Raw | Raw | Canonicalized | Canonicalized | Canonicalized | Canonicalized |
|---|---|---|---|---|---|---|---|---|
| **Scope** | **General (10)** | **Specialized (4)** | **Long-sequence (3)** | **All (17)** | **General (10)** | **Specialized (4)** | **Long-sequence (3)** | **All (17)** |
| **CE FPR %** | **2.19** | **3.38** | 6.65 | **3.26** | **1.13** | **2.51** | 5.90 | **2.30** |
| **RGSP FPR %** | 2.35 | 4.78 | **5.87** | 3.54 | 1.26 | 3.09 | **5.34** | 2.41 |
| **Overgeneration reduction Δ pp** | -0.16 | -1.40 | +0.78 | -0.28 | -0.12 | -0.58 | +0.56 | -0.11 |
| **CE FNR %** | **11.94** | **5.56** | **31.69** | **13.92** | **8.87** | **5.08** | **24.48** | **10.73** |
| **RGSP FNR %** | 12.67 | 8.82 | 39.24 | 16.45 | 10.13 | 6.38 | 33.26 | 13.33 |
| **Omission increase Δ pp** | +0.74 | +3.26 | +7.54 | +2.53 | +1.26 | +1.30 | +8.78 | +2.60 |
| **K−/K+** | 10/10 | 4/4 | 3/3 | 17/17 | 10/10 | 4/4 | 3/3 | 17/17 |

## Table 39. Atomic stereochemical labels †

@ or @@; R/S configuration is not determined.

| Protocol | Raw | Raw | Raw | Raw | Canonicalized | Canonicalized | Canonicalized | Canonicalized |
|---|---|---|---|---|---|---|---|---|
| **Scope** | **General (10)** | **Specialized (4)** | **Long-sequence (3)** | **All (17)** | **General (10)** | **Specialized (4)** | **Long-sequence (3)** | **All (17)** |
| **CE FPR %** | 0.74 | **0.94** | **2.51** | **1.10** | **0.49** | **0.78** | **1.63** | **0.76** |
| **RGSP FPR %** | **0.68** | 1.09 | 5.26 | 1.59 | 0.52 | 0.90 | 3.65 | 1.16 |
| **Overgeneration reduction Δ pp** | +0.06 | -0.15 | -2.75 | -0.49 | -0.02 | -0.12 | -2.02 | -0.40 |
| **CE FNR %** | **7.30** | 5.90 | **15.69** | **8.45** | **5.88** | 4.82 | **13.36** | **6.95** |
| **RGSP FNR %** | 8.03 | **5.36** | 18.17 | 9.19 | 6.52 | **4.26** | 17.85 | 7.99 |

| Protocol | Raw | Raw | Raw | Raw | Canonicalized | Canonicalized | Canonicalized | Canonicalized |
|---|---|---|---|---|---|---|---|---|
| **Scope** | **General (10)** | **Specialized (4)** | **Long-sequence (3)** | **All (17)** | **General (10)** | **Specialized (4)** | **Long-sequence (3)** | **All (17)** |
| **Omission increase Δ pp** | +0.73 | -0.54 | +2.48 | +0.74 | +0.64 | -0.56 | +4.48 | +1.04 |
| **K−/K+** | 10/10 | 4/4 | 3/3 | 17/17 | 10/10 | 4/4 | 3/3 | 17/17 |

## Table 40. Double-bond direction symbols

/ or backslash, combined as one category.

| Protocol | Raw | Raw | Raw | Raw | Canonicalized | Canonicalized | Canonicalized | Canonicalized |
|---|---|---|---|---|---|---|---|---|
| **Scope** | **General (10)** | **Specialized (4)** | **Long-sequence (3)** | **All (17)** | **General (10)** | **Specialized (4)** | **Long-sequence (3)** | **All (17)** |
| **CE FPR %** | **1.02** | 0.80 | **1.86** | **1.12** | **0.84** | **0.33** | **0.61** | **0.68** |
| **RGSP FPR %** | 1.33 | **0.46** | 2.66 | 1.36 | 1.04 | 0.38 | 2.71 | 1.18 |
| **Overgeneration reduction Δ pp** | -0.31 | +0.34 | -0.81 | -0.24 | -0.20 | -0.05 | -2.10 | -0.50 |
| **CE FNR %** | 27.62 | **17.03** | 60.38 | 30.91 | 11.01 | 18.86 | 59.30 | 21.38 |
| **RGSP FNR %** | **26.91** | 19.07 | **50.12** | **29.16** | **10.18** | **14.28** | **47.53** | **17.74** |
| **Omission increase Δ pp** | -0.71 | +2.04 | -10.26 | -1.75 | -0.83 | -4.57 | -11.77 | -3.64 |
| **K−/K+** | 10/10 | 4/4 | 3/3 | 17/17 | 10/10 | 4/4 | 3/3 | 17/17 |

## Table 41. Multiple components †

Dots outside brackets.

| Protocol | Raw | Raw | Raw | Raw | Canonicalized | Canonicalized | Canonicalized | Canonicalized |
|---|---|---|---|---|---|---|---|---|
| **Scope** | **General (10)** | **Specialized (4)** | **Long-sequence (3)** | **All (17)** | **General (10)** | **Specialized (4)** | **Long-sequence (3)** | **All (17)** |
| **CE FPR %** | 4.87 | 6.63 | 10.22 | 6.23 | 4.11 | 5.27 | 8.23 | 5.11 |
| **RGSP FPR %** | **4.38** | **4.67** | **8.11** | **5.11** | **3.74** | **4.13** | **5.58** | **4.15** |
| **Overgeneration reduction Δ pp** | +0.48 | +1.96 | +2.11 | +1.12 | +0.37 | +1.15 | +2.65 | +0.96 |
| **CE FNR %** | **37.63** | 51.79 | — | 40.20 | **33.54** | 4.00 | — | **30.59** |
| **RGSP FNR %** | 42.47 | **1.79** | — | **35.07** | 39.14 | 4.00 | — | 35.63 |
| **Omission increase Δ pp** | +4.84 | -50.00 | — | -5.13 | +5.60 | -0.00 | — | +5.04 |
| **K−/K+** | 10/9 | 4/2 | 3/0 | 17/11 | 10/9 | 4/1 | 3/0 | 17/10 |

## Table 42. Isotope labels †

A bracketed atom beginning with a mass number and element; nuclide-identity correctness is not assessed.

| Protocol | Raw | Raw | Raw | Raw | Canonicalized | Canonicalized | Canonicalized | Canonicalized |
|---|---|---|---|---|---|---|---|---|
| **Scope** | **General (10)** | **Specialized (4)** | **Long-sequence (3)** | **All (17)** | **General (10)** | **Specialized (4)** | **Long-sequence (3)** | **All (17)** |
| **CE FPR %** | **0.30** | 11.11 | 0.11 | 1.70 | **0.16** | **18.12** | 0.00 | **3.50** |
| **RGSP FPR %** | 0.34 | **5.56** | 0.11 | **0.99** | 0.20 | 21.01 | 0.00 | 4.07 |
| **Overgeneration reduction Δ pp** | -0.05 | +5.56 | +0.00 | +0.71 | -0.04 | -2.90 | +0.00 | -0.57 |
| **CE FNR %** | 27.75 | **45.66** | 15.00 | 29.98 | 23.21 | **42.43** | 16.19 | 27.20 |
| **RGSP FNR %** | **18.87** | 48.85 | **6.11** | **24.32** | **17.26** | 43.72 | **11.43** | **23.57** |
| **Omission increase Δ pp** | -8.88 | +3.19 | -8.89 | -5.66 | -5.95 | +1.28 | -4.76 | -3.63 |
| **K−/K+** | 10/8 | 2/4 | 3/3 | 15/15 | 10/7 | 3/4 | 3/3 | 16/14 |

## Table 43. Two-digit and extended ring numbers †

% outside brackets.

| Protocol | Raw | Raw | Raw | Raw | Canonicalized | Canonicalized | Canonicalized | Canonicalized |
|---|---|---|---|---|---|---|---|---|
| **Scope** | **General (10)** | **Specialized (4)** | **Long-sequence (3)** | **All (17)** | **General (10)** | **Specialized (4)** | **Long-sequence (3)** | **All (17)** |
| **CE FPR %** | 0.02 | **0.01** | **0.22** | **0.05** | 0.00 | 0.00 | 0.00 | 0.00 |
| **RGSP FPR %** | 0.02 | 0.75 | 0.56 | 0.29 | 0.00 | 0.00 | 0.00 | 0.00 |
| **Overgeneration reduction Δ pp** | +0.00 | -0.74 | -0.33 | -0.23 | +0.00 | +0.00 | +0.00 | +0.00 |
| **CE FNR %** | **62.50** | 100.00 | — | **75.00** | — | — | — | — |
| **RGSP FNR %** | 75.00 | 100.00 | — | 83.33 | — | — | — | — |
| **Omission increase Δ pp** | +12.50 | -0.00 | — | +8.33 | — | — | — | — |
| **K−/K+** | 10/2 | 4/1 | 3/0 | 17/3 | 10/0 | 4/0 | 3/0 | 17/0 |

## Table 44. Explicit double bonds

= outside brackets.

| Protocol | Raw | Raw | Raw | Raw | Canonicalized | Canonicalized | Canonicalized | Canonicalized |
|---|---|---|---|---|---|---|---|---|
| **Scope** | **General (10)** | **Specialized (4)** | **Long-sequence (3)** | **All (17)** | **General (10)** | **Specialized (4)** | **Long-sequence (3)** | **All (17)** |
| **CE FPR %** | 3.29 | 0.83 | 1.96 | 2.48 | 2.21 | **1.16** | 22.22 | 5.50 |
| **RGSP FPR %** | **2.79** | **0.71** | **0.00** | **1.81** | **1.99** | 1.23 | **0.00** | **1.46** |
| **Overgeneration reduction Δ pp** | +0.51 | +0.12 | +1.96 | +0.67 | +0.23 | -0.07 | +22.22 | +4.04 |
| **CE FNR %** | 18.30 | **17.60** | 2.61 | **15.36** | 1.82 | **1.07** | 0.59 | **1.43** |
| **RGSP FNR %** | **18.10** | 18.71 | **2.60** | 15.51 | **1.74** | 2.69 | **0.32** | 1.71 |

| Protocol | Raw | Raw | Raw | Raw | Canonicalized | Canonicalized | Canonicalized | Canonicalized |
|---|---|---|---|---|---|---|---|---|
| **Scope** | **General (10)** | **Specialized (4)** | **Long-sequence (3)** | **All (17)** | **General (10)** | **Specialized (4)** | **Long-sequence (3)** | **All (17)** |
| **Omission increase Δ pp** | -0.19 | +1.11 | -0.01 | +0.15 | -0.08 | +1.62 | -0.27 | +0.29 |
| **K−/K+** | 10/10 | 4/4 | 3/3 | 17/17 | 10/10 | 4/4 | 3/3 | 17/17 |

## Table 45. Explicit triple bonds

# outside brackets.

| Protocol | Raw | Raw | Raw | Raw | Canonicalized | Canonicalized | Canonicalized | Canonicalized |
|---|---|---|---|---|---|---|---|---|
| **Scope** | **General (10)** | **Specialized (4)** | **Long-sequence (3)** | **All (17)** | **General (10)** | **Specialized (4)** | **Long-sequence (3)** | **All (17)** |
| **CE FPR %** | 0.32 | 0.12 | **0.00** | **0.22** | 0.10 | 0.12 | 0.00 | 0.08 |
| **RGSP FPR %** | 0.32 | 0.12 | 0.15 | 0.25 | 0.10 | **0.10** | 0.00 | 0.08 |
| **Overgeneration reduction Δ pp** | -0.01 | +0.00 | -0.15 | -0.03 | -0.00 | +0.01 | +0.00 | +0.00 |
| **CE FNR %** | 3.44 | 15.80 | **41.48** | 13.06 | 2.78 | **2.78** | **36.51** | **8.73** |
| **RGSP FNR %** | **3.35** | **4.21** | 42.59 | **10.48** | **2.51** | 3.56 | 44.44 | 10.16 |
| **Omission increase Δ pp** | -0.09 | -11.59 | +1.11 | -2.59 | -0.27 | +0.79 | +7.94 | +1.43 |
| **K−/K+** | 10/10 | 4/4 | 3/3 | 17/17 | 10/10 | 4/4 | 3/3 | 17/17 |

## Table 46. Explicit aromatic bonds

: outside brackets; this is not equivalent to aromatic-ring presence.

| Protocol | Raw | Raw | Raw | Raw | Canonicalized | Canonicalized | Canonicalized | Canonicalized |
|---|---|---|---|---|---|---|---|---|
| **Scope** | **General (10)** | **Specialized (4)** | **Long-sequence (3)** | **All (17)** | **General (10)** | **Specialized (4)** | **Long-sequence (3)** | **All (17)** |
| **CE FPR %** | 0.10 | 0.01 | 0.00 | 0.06 | **0.08** | 0.00 | 0.00 | 0.05 |
| **RGSP FPR %** | 0.10 | **0.00** | 0.00 | 0.06 | 0.09 | 0.00 | 0.00 | 0.05 |
| **Overgeneration reduction Δ pp** | -0.01 | +0.01 | +0.00 | -0.00 | -0.01 | +0.00 | +0.00 | -0.01 |
| **CE FNR %** | **76.67** | — | — | **76.67** | **60.00** | — | — | **60.00** |
| **RGSP FNR %** | 81.94 | — | — | 81.94 | 100.00 | — | — | 100.00 |
| **Omission increase Δ pp** | +5.26 | — | — | +5.26 | +40.00 | — | — | +40.00 |
| **K−/K+** | 10/2 | 4/0 | 3/0 | 17/2 | 10/1 | 4/0 | 3/0 | 17/1 |

## Table 47. Positive charges

+ inside brackets only.

| Protocol | Raw | Raw | Raw | Raw | Canonicalized | Canonicalized | Canonicalized | Canonicalized |
|---|---|---|---|---|---|---|---|---|
| **Scope** | **General (10)** | **Specialized (4)** | **Long-sequence (3)** | **All (17)** | **General (10)** | **Specialized (4)** | **Long-sequence (3)** | **All (17)** |
| **CE FPR %** | **1.50** | **1.60** | 4.84 | 2.11 | **0.54** | **1.24** | 4.48 | 1.40 |
| **RGSP FPR %** | 1.55 | 2.08 | **3.22** | **1.97** | 0.55 | 1.57 | **3.20** | **1.26** |
| **Overgeneration reduction Δ pp** | -0.04 | -0.49 | +1.62 | +0.15 | -0.01 | -0.34 | +1.27 | +0.14 |
| **CE FNR %** | **13.74** | **9.07** | **37.47** | **16.83** | **9.58** | **5.13** | **28.06** | **11.79** |
| **RGSP FNR %** | 14.51 | 10.28 | 46.71 | 19.19 | 10.72 | 8.14 | 46.14 | 16.36 |
| **Omission increase Δ pp** | +0.77 | +1.21 | +9.23 | +2.37 | +1.15 | +3.01 | +18.07 | +4.57 |
| **K−/K+** | 10/10 | 4/4 | 3/3 | 17/17 | 10/10 | 4/4 | 3/3 | 17/17 |

## Table 48. Negative charges

- inside brackets only; explicit single bonds are not counted as charges.

| Protocol | Raw | Raw | Raw | Raw | Canonicalized | Canonicalized | Canonicalized | Canonicalized |
|---|---|---|---|---|---|---|---|---|
| **Scope** | **General (10)** | **Specialized (4)** | **Long-sequence (3)** | **All (17)** | **General (10)** | **Specialized (4)** | **Long-sequence (3)** | **All (17)** |
| **CE FPR %** | **1.87** | **2.63** | 6.21 | **2.81** | **0.91** | **2.01** | 5.39 | **1.96** |
| **RGSP FPR %** | 1.97 | 3.83 | **5.25** | 2.99 | 1.00 | 2.26 | **5.31** | 2.06 |
| **Overgeneration reduction Δ pp** | -0.10 | -1.20 | +0.96 | -0.17 | -0.09 | -0.25 | +0.08 | -0.10 |
| **CE FNR %** | **18.56** | **3.94** | **16.87** | **14.82** | **13.43** | **2.48** | **15.28** | **11.18** |
| **RGSP FNR %** | 19.12 | 19.27 | 33.40 | 21.67 | 14.46 | 3.57 | 18.06 | 12.53 |
| **Omission increase Δ pp** | +0.56 | +15.33 | +16.53 | +6.85 | +1.03 | +1.09 | +2.78 | +1.35 |
| **K−/K+** | 10/10 | 4/4 | 3/3 | 17/17 | 10/10 | 4/4 | 3/3 | 17/17 |

## Table 49. Forward slash

/ outside brackets; string-level diagnostic only.

| Protocol | Raw | Raw | Raw | Raw | Canonicalized | Canonicalized | Canonicalized | Canonicalized |
|---|---|---|---|---|---|---|---|---|
| **Scope** | **General (10)** | **Specialized (4)** | **Long-sequence (3)** | **All (17)** | **General (10)** | **Specialized (4)** | **Long-sequence (3)** | **All (17)** |
| **CE FPR %** | **1.02** | 0.79 | **1.86** | **1.11** | **0.84** | **0.33** | **0.61** | **0.68** |
| **RGSP FPR %** | 1.33 | **0.46** | 2.66 | 1.36 | 1.04 | 0.38 | 2.71 | 1.18 |
| **Overgeneration reduction Δ pp** | -0.30 | +0.33 | -0.81 | -0.24 | -0.20 | -0.05 | -2.10 | -0.50 |
| **CE FNR %** | 27.60 | **17.03** | 60.38 | 30.90 | 11.02 | 18.86 | 59.30 | 21.38 |
| **RGSP FNR %** | **26.94** | 19.07 | **50.12** | **29.18** | **10.19** | **14.28** | **47.53** | **17.74** |

| Protocol | Raw | Raw | Raw | Raw | Canonicalized | Canonicalized | Canonicalized | Canonicalized |
|---|---|---|---|---|---|---|---|---|
| **Scope** | **General (10)** | **Specialized (4)** | **Long-sequence (3)** | **All (17)** | **General (10)** | **Specialized (4)** | **Long-sequence (3)** | **All (17)** |
| **Omission increase Δ pp** | -0.66 | +2.04 | -10.26 | -1.72 | -0.82 | -4.57 | -11.77 | -3.64 |
| **K−/K+** | 10/10 | 4/4 | 3/3 | 17/17 | 10/10 | 4/4 | 3/3 | 17/17 |

## Table 50. Backslash

Backslashes outside brackets; string-level diagnostic only.

| Protocol | Raw | Raw | Raw | Raw | Canonicalized | Canonicalized | Canonicalized | Canonicalized |
|---|---|---|---|---|---|---|---|---|
| **Scope** | **General (10)** | **Specialized (4)** | **Long-sequence (3)** | **All (17)** | **General (10)** | **Specialized (4)** | **Long-sequence (3)** | **All (17)** |
| **CE FPR %** | **1.15** | 0.96 | **2.65** | **1.37** | **0.79** | 0.65 | **1.67** | **0.91** |
| **RGSP FPR %** | 1.37 | **0.72** | 3.53 | 1.60 | 0.89 | **0.40** | 2.98 | 1.15 |
| **Overgeneration reduction Δ pp** | -0.23 | +0.24 | -0.88 | -0.23 | -0.10 | +0.25 | -1.31 | -0.23 |
| **CE FNR %** | 49.88 | **58.89** | 75.56 | 56.39 | 30.08 | 20.59 | 77.07 | 38.21 |
| **RGSP FNR %** | **48.50** | 63.49 | **67.68** | **54.90** | **28.77** | **17.65** | **51.93** | **31.92** |
| **Omission increase Δ pp** | -1.39 | +4.60 | -7.88 | -1.48 | -1.30 | -2.94 | -25.15 | -6.29 |
| **K−/K+** | 10/10 | 4/3 | 3/3 | 17/16 | 10/10 | 4/2 | 3/3 | 17/15 |

## Table 51. Wildcard atoms

*.

| Protocol | Raw | Raw | Raw | Raw | Canonicalized | Canonicalized | Canonicalized | Canonicalized |
|---|---|---|---|---|---|---|---|---|
| **Scope** | **General (10)** | **Specialized (4)** | **Long-sequence (3)** | **All (17)** | **General (10)** | **Specialized (4)** | **Long-sequence (3)** | **All (17)** |
| **CE FPR %** | 1.60 | 0.01 | 0.00 | 0.94 | 0.00 | 0.01 | 0.00 | 0.00 |
| **RGSP FPR %** | **1.35** | **0.00** | 0.00 | **0.79** | 0.00 | **0.00** | 0.00 | 0.00 |
| **Overgeneration reduction Δ pp** | +0.25 | +0.01 | +0.00 | +0.15 | -0.00 | +0.01 | +0.00 | +0.00 |
| **CE FNR %** | 69.52 | — | — | 69.52 | 72.99 | — | — | 72.99 |
| **RGSP FNR %** | **66.24** | — | — | **66.24** | **69.40** | — | — | **69.40** |
| **Omission increase Δ pp** | -3.28 | — | — | -3.28 | -3.59 | — | — | -3.59 |
| **K−/K+** | 10/6 | 4/0 | 3/0 | 17/6 | 10/6 | 4/0 | 3/0 | 17/6 |

### Table 52. Coordination-direction symbols

< or > outside brackets.

| Protocol | Raw | Raw | Raw | Raw | Canonicalized | Canonicalized | Canonicalized | Canonicalized |
|---|---|---|---|---|---|---|---|---|
| **Scope** | **General (10)** | **Specialized (4)** | **Long-sequence (3)** | **All (17)** | **General (10)** | **Specialized (4)** | **Long-sequence (3)** | **All (17)** |
| **CE FPR %** | 0.10 | 2.61 | 0.00 | 0.68 | **0.04** | 0.26 | 0.00 | 0.09 |
| **RGSP FPR %** | **0.09** | **2.38** | 0.00 | **0.61** | 0.05 | **0.00** | 0.00 | **0.03** |
| **Overgeneration reduction Δ pp** | +0.01 | +0.24 | +0.00 | +0.06 | -0.00 | +0.26 | +0.00 | +0.06 |
| **CE FNR %** | **41.60** | — | — | **41.60** | **56.67** | — | — | **56.67** |
| **RGSP FNR %** | 44.40 | — | — | 44.40 | 60.00 | — | — | 60.00 |
| **Omission increase Δ pp** | +2.80 | — | — | +2.80 | +3.33 | — | — | +3.33 |
| **K−/K+** | 10/1 | 4/0 | 3/0 | 17/1 | 10/2 | 4/0 | 3/0 | 17/2 |

### Table 53. Any bond

~ outside brackets.

| Protocol | Raw | Raw | Raw | Raw | Canonicalized | Canonicalized | Canonicalized | Canonicalized |
|---|---|---|---|---|---|---|---|---|
| **Scope** | **General (10)** | **Specialized (4)** | **Long-sequence (3)** | **All (17)** | **General (10)** | **Specialized (4)** | **Long-sequence (3)** | **All (17)** |
| **CE FPR %** | 0.02 | 0.00 | 0.00 | 0.01 | 0.01 | 0.00 | 0.00 | 0.01 |
| **RGSP FPR %** | 0.02 | 0.00 | 0.00 | 0.01 | 0.01 | 0.00 | 0.00 | **0.00** |
| **Overgeneration reduction Δ pp** | +0.00 | +0.00 | +0.00 | +0.00 | +0.00 | +0.00 | +0.00 | +0.00 |
| **CE FNR %** | — | — | — | — | — | — | — | — |
| **RGSP FNR %** | — | — | — | — | — | — | — | — |
| **Omission increase Δ pp** | — | — | — | — | — | — | — | — |
| **K−/K+** | 10/0 | 4/0 | 3/0 | 17/0 | 10/0 | 4/0 | 3/0 | 17/0 |

## B.3 Nuclides Metals Charges and Chelation-Related Structures

Additions and omissions are determined by property-multiset differences and may occur simultaneously. They are not the reference-negative FPR and reference-positive FNR above. Both use the number of samples in the jointly parseable paired subset as the denominator. Positive recovery failure uses property-positive samples in the full parseable-reference set and counts invalid predictions and incomplete property recovery as failures. Kc/Kp indicate dataset counts for the common-subset and positive-recovery-failure macro-averages. Motifs indicate only the presence of library patterns; nonmatches do not establish absence of a chelator.

Tables 54–63 report nuclide, metal and connectivity diagnostics.

**Table 54. Nuclide–element composition**

| Scope | General (10) | Specialized (4) | Long-sequence (3) | All (17) |
| --- | --- | --- | --- | --- |
| **CE additions (%)** | **0.21** | **1.71** | 0.00 | **0.53** |
| **RGSP additions (%)** | 0.37 | 2.37 | 0.00 | 0.77 |
| **CE omissions (%)** | 0.72 | 44.36 | **2.14** | 11.24 |
| **RGSP omissions (%)** | **0.71** | **41.76** | 2.61 | **10.71** |
| **CE positive recovery failure (%)** | 47.70 | **53.22** | **91.11** | 57.86 |
| **RGSP positive recovery failure (%)** | **41.11** | 57.09 | 100.00 | **57.15** |
| **Kc/Kp** | 10/8 | 4/4 | 3/3 | 17/15 |

Reference-positive support (counted separately by dataset; not used for pooled ratios): Indigo5704: 3; ChemDraw5704: 3; RDKit5704: 3; ACS: 8; CLEF: 29; USPTO: 3; Staker: 1180; MolRecBenchWild: 9; Radiochemical95: 82; Chelator100: 8; EVAL4: 300; Radio2746: 2746; EVAL5_gt50: 12; EVAL5_gt70: 10; EVAL5_gt100: 6.

**Table 55. Metal-element composition**

| Scope | General (10) | Specialized (4) | Long-sequence (3) | All (17) |
| --- | --- | --- | --- | --- |
| **CE additions (%)** | **0.37** | **0.26** | **0.31** | **0.33** |
| **RGSP additions (%)** | 0.57 | 0.52 | 0.56 | 0.56 |
| **CE omissions (%)** | **0.05** | **0.31** | 0.00 | **0.10** |
| **RGSP omissions (%)** | 0.06 | 0.57 | 0.00 | 0.17 |
| **CE positive recovery failure (%)** | **21.50** | **51.13** | — | **28.91** |
| **RGSP positive recovery failure (%)** | 24.19 | 51.54 | — | 31.03 |
| **Kc/Kp** | 10/9 | 4/3 | 3/0 | 17/12 |

Reference-positive support (counted separately by dataset; not used for pooled ratios): Indigo5704: 5; ChemDraw5704: 5; RDKit5704: 5; ACS: 4; CLEF: 3; USPTO: 5; UOB: 7; Staker: 277; MolRecBenchWild: 78; Radiochemical95: 9; Chelator100: 13; Radio2746: 66.

## Table 56. Charged-element–charge composition

| Scope | General (10) | Specialized (4) | Long-sequence (3) | All (17) |
|---|---|---|---|---|
| **CE additions (%)** | **1.25** | **3.37** | **8.53** | **3.03** |
| **RGSP additions (%)** | 1.35 | 3.61 | 8.76 | 3.19 |
| **CE omissions (%)** | **0.67** | 2.02 | **6.17** | **1.96** |
| **RGSP omissions (%)** | 0.73 | **2.00** | 7.91 | 2.30 |
| **CE positive recovery failure (%)** | **23.09** | 39.68 | **78.91** | **36.84** |
| **RGSP positive recovery failure (%)** | 23.24 | **39.65** | 82.30 | 37.52 |
| **Kc/Kp** | 10/10 | 4/4 | 3/3 | 17/17 |

Reference-positive support (counted separately by dataset; not used for pooled ratios): Indigo5704: 164; ChemDraw5704: 164; RDKit5704: 164; ACS: 23; CLEF: 19; JPO: 4; USPTO: 155; UOB: 258; Staker: 1031; MolRecBenchWild: 160; Radiochemical95: 6; Chelator100: 27; EVAL4: 34; Radio2746: 259; EVAL5_gt50: 77; EVAL5_gt70: 65; EVAL5_gt100: 42.

## Table 57. Nuclide first-order neighborhoods

| Scope | General (10) | Specialized (4) | Long-sequence (3) | All (17) |
|---|---|---|---|---|
| **CE additions (%)** | **0.23** | **2.92** | **1.11** | **1.02** |
| **RGSP additions (%)** | 0.40 | 3.51 | 1.27 | 1.29 |
| **CE omissions (%)** | 0.74 | 45.56 | **2.14** | 11.53 |
| **RGSP omissions (%)** | 0.74 | **42.89** | 2.61 | **10.99** |
| **CE positive recovery failure (%)** | 48.27 | **54.25** | **91.11** | **58.43** |
| **RGSP positive recovery failure (%)** | **43.31** | 58.05 | 100.00 | 58.58 |
| **Kc/Kp** | 10/8 | 4/4 | 3/3 | 17/15 |

Reference-positive support (counted separately by dataset; not used for pooled ratios): Indigo5704: 3; ChemDraw5704: 3; RDKit5704: 3; ACS: 8; CLEF: 29; USPTO: 3; Staker: 1180; MolRecBenchWild: 9; Radiochemical95: 82; Chelator100: 8; EVAL4: 300; Radio2746: 2746; EVAL5_gt50: 12; EVAL5_gt70: 10; EVAL5_gt100: 6.

## Table 58. Metal first-order neighborhoods

| Scope | General (10) | Specialized (4) | Long-sequence (3) | All (17) |
|---|---|---|---|---|
| **CE additions (%)** | **0.61** | **0.76** | **0.31** | **0.59** |

| Scope | General (10) | Specialized (4) | Long-sequence (3) | All (17) |
| --- | --- | --- | --- | --- |
| **RGSP additions (%)** | 0.78 | 1.02 | 0.56 | 0.79 |
| **CE omissions (%)** | 0.30 | **0.82** | 0.00 | **0.37** |
| **RGSP omissions (%)** | **0.29** | 1.08 | 0.00 | 0.42 |
| **CE positive recovery failure (%)** | **35.33** | **73.85** | — | **44.96** |
| **RGSP positive recovery failure (%)** | 35.53 | 78.48 | — | 46.27 |
| **Kc/Kp** | 10/9 | 4/3 | 3/0 | 17/12 |

Reference-positive support (counted separately by dataset; not used for pooled ratios): Indigo5704: 5; ChemDraw5704: 5; RDKit5704: 5; ACS: 4; CLEF: 3; USPTO: 5; UOB: 7; Staker: 277; MolRecBenchWild: 78; Radiochemical95: 9; Chelator100: 13; Radio2746: 66.

## Table 59. Cyclen-type 12-membered tetraaza ring skeleton

| Scope | General (10) | Specialized (4) | Long-sequence (3) | All (17) |
| --- | --- | --- | --- | --- |
| **CE additions (%)** | **0.00** | 0.01 | 0.00 | 0.00 |
| **RGSP additions (%)** | 0.01 | **0.00** | 0.00 | 0.00 |
| **CE omissions (%)** | 0.02 | 0.14 | 0.00 | 0.05 |
| **RGSP omissions (%)** | 0.02 | **0.13** | 0.00 | **0.04** |
| **CE positive recovery failure (%)** | 44.10 | 89.63 | — | 61.17 |
| **RGSP positive recovery failure (%)** | **42.67** | **82.59** | — | **57.64** |
| **Kc/Kp** | 10/5 | 4/3 | 3/0 | 17/8 |

Reference-positive support (counted separately by dataset; not used for pooled ratios): Indigo5704: 14; ChemDraw5704: 14; RDKit5704: 14; USPTO: 15; Staker: 6; Radiochemical95: 10; EVAL4: 1; Radio2746: 9.

## Table 60. TACN-type nine-membered triaza ring skeleton

| Scope | General (10) | Specialized (4) | Long-sequence (3) | All (17) |
| --- | --- | --- | --- | --- |
| **CE additions (%)** | 0.01 | 0.02 | 0.00 | 0.01 |
| **RGSP additions (%)** | 0.01 | 0.02 | 0.00 | 0.01 |
| **CE omissions (%)** | 0.00 | 0.00 | 0.00 | 0.00 |
| **RGSP omissions (%)** | 0.00 | 0.00 | 0.00 | 0.00 |

| Scope | General (10) | Specialized (4) | Long-sequence (3) | All (17) |
| --- | --- | --- | --- | --- |
| **CE positive recovery failure (%)** | 87.50 | 100.00 | — | 91.67 |
| **RGSP positive recovery failure (%)** | **75.00** | 100.00 | — | **83.33** |
| **Kc/Kp** | 10/2 | 4/1 | 3/0 | 17/3 |

Reference-positive support (counted separately by dataset; not used for pooled ratios): Staker: 4; MolRecBenchWild: 1; Radio2746: 3.

## Table 61. Iminodiacetate connection motif

| Scope | General (10) | Specialized (4) | Long-sequence (3) | All (17) |
| --- | --- | --- | --- | --- |
| **CE additions (%)** | 0.01 | **0.12** | 0.56 | 0.13 |
| **RGSP additions (%)** | **0.00** | 0.14 | **0.00** | **0.03** |
| **CE omissions (%)** | 0.01 | 0.00 | 0.00 | 0.00 |
| **RGSP omissions (%)** | 0.01 | 0.00 | 0.00 | 0.00 |
| **CE positive recovery failure (%)** | 17.86 | — | — | 17.86 |
| **RGSP positive recovery failure (%)** | **15.31** | — | — | **15.31** |
| **Kc/Kp** | 10/7 | 4/0 | 3/0 | 17/7 |

Reference-positive support (counted separately by dataset; not used for pooled ratios): Indigo5704: 4; ChemDraw5704: 4; RDKit5704: 4; JPO: 1; USPTO: 4; UOB: 2; Staker: 14.

## Table 62. Hydroxamate connection motif

| Scope | General (10) | Specialized (4) | Long-sequence (3) | All (17) |
| --- | --- | --- | --- | --- |
| **CE additions (%)** | 0.02 | **0.13** | 0.73 | 0.17 |
| **RGSP additions (%)** | 0.02 | 0.31 | **0.24** | **0.13** |
| **CE omissions (%)** | 0.03 | 0.13 | 1.98 | 0.40 |
| **RGSP omissions (%)** | **0.02** | **0.12** | **1.27** | **0.27** |
| **CE positive recovery failure (%)** | 3.55 | 60.26 | 92.59 | 34.78 |
| **RGSP positive recovery failure (%)** | **3.39** | **43.59** | **54.81** | **23.03** |
| **Kc/Kp** | 10/8 | 4/3 | 3/3 | 17/14 |

Reference-positive support (counted separately by dataset; not used for pooled ratios): Indigo5704: 76; ChemDraw5704: 76; RDKit5704: 76; CLEF: 4; JPO: 1; USPTO: 76; Staker: 240; MolRecBenchWild: 2; Radiochemical95: 2; EVAL4: 2; Radio2746: 13; EVAL5_gt50: 9; EVAL5_gt70: 5; EVAL5_gt100: 5.

**Table 63. Explicit metal-to-library-skeleton connectivity**

| Scope | General (10) | Specialized (4) | Long-sequence (3) | All (17) |
| --- | --- | --- | --- | --- |
| **CE additions (%)** | 0.00 | 0.00 | 0.00 | 0.00 |
| **RGSP additions (%)** | 0.00 | 0.00 | 0.00 | 0.00 |
| **CE omissions (%)** | 0.00 | 0.00 | 0.00 | 0.00 |
| **RGSP omissions (%)** | 0.00 | 0.00 | 0.00 | 0.00 |
| **CE positive recovery failure (%)** | — | 100.00 | — | 100.00 |
| **RGSP positive recovery failure (%)** | — | 100.00 | — | 100.00 |
| **Kc/Kp** | 10/0 | 4/1 | 3/0 | 17/1 |

Reference-positive support (counted separately by dataset; not used for pooled ratios): Radiochemical95: 8.

## B.4 Parsing Coverage and Invalid Predictions

This table reports support counts and parsing coverage by dataset without pooling counts into an overall error rate. Wild contains many extended labels that cannot be parsed under the current RDKit protocol, so its specialized-property diagnostics cover only the parseable subset and do not represent the full Wild dataset.

Tables 64 and 65 report parsing coverage and invalid predictions.

**Table 64. Parsing coverage and invalid predictions by dataset**

| Dataset | Indigo5704 | ChemDraw5704 | RDKit5704 | ACS | CLEF | JPO | USPTO |
| --- | --- | --- | --- | --- | --- | --- | --- |
| **Scoring samples** | 5704 | 5704 | 5704 | 331 | 991 | 449 | 5668 |
| **Unparseable labels** | 0 | 0 | 0 | 53 | 86 | 0 | 88 |
| **Jointly parseable samples** | 5510 | 5552 | 4878 | 264 | 900 | 431 | 5554 |
| **CE invalid predictions** | 93 | 89 | 521 | 12 | 11 | 11 | 18 |
| **RGSP invalid predictions** | 120 | 90 | 560 | 11 | 7 | 9 | 15 |

**Table 64 (continued)**

| Dataset | UOB | Staker | MolRecBenchWild | Radiochemical95 | Chelator100 | EVAL4 | Radio2746 |
| --- | --- | --- | --- | --- | --- | --- | --- |
| **Scoring samples** | 4972 | 22796 | 4821 | 95 | 100 | 300 | 2746 |
| **Unparseable labels** | 0 | 444 | 3262 | 7 | 0 | 0 | 0 |
| **Jointly parseable samples** | 4950 | 17988 | 1447 | 66 | 97 | 260 | 2215 |
| **CE invalid predictions** | 7 | 2611 | 430 | 21 | 1 | 23 | 316 |
| **RGSP invalid predictions** | 18 | 3161 | 408 | 21 | 2 | 25 | 346 |

**Table 64 (continued)**

| Dataset | EVAL5_gt50 | EVAL5_gt70 | EVAL5_gt100 |
| --- | --- | --- | --- |
| **Scoring samples** | 300 | 300 | 300 |
| **Unparseable labels** | 0 | 0 | 0 |
| **Jointly parseable samples** | 211 | 215 | 137 |
| **CE invalid predictions** | 63 | 58 | 109 |
| **RGSP invalid predictions** | 47 | 47 | 103 |

**Table 65. Macro-averaged fractions of invalid predictions on full manifests**

| Scope | General (10) | Specialized (4) | Long-sequence (3) | All (17) |
| --- | --- | --- | --- | --- |
| **CE invalid (%)** | **4.03** | **10.57** | 25.56 | 9.37 |
| **RGSP invalid (%)** | 4.25 | 11.26 | **21.89** | **9.01** |
| **Datasets K** | 10 | 4 | 3 | 17 |

## B.5 Samples with at Least One Error and Supplementary Specialized-Property Diagnostics

We provide two supplementary diagnostics using free-generation predictions on the same 17 fixed manifests. String diagnostics check presence across 11 symbol categories and count samples with at least one category absent from the reference but present in the prediction, or present in the reference but absent from the prediction. Samples with multiple category errors are counted only once. Specialized-property diagnostics compare nuclide–element composition, charges, metals, local connections, and library chelation-related skeletons, without equating symbol presence with correct identity or connectivity. Both diagnostics calculate fractions within each dataset and then apply equal-weight macro-averaging, without pooling sample counts or averaging symbol categories again.

Table 66 summarizes samples with at least one error.

**Table 66. Macro-averaged proportions of samples with symbol or specialized-property errors (%)**

| Scope | General (10) | General (10) | Specialized (4) | Specialized (4) | Long-sequence (3) | Long-sequence (3) | All (17) | All (17) |
|---|---|---|---|---|---|---|---|---|
| **Diagnostic protocol** | Symbol categories (full manifest) | Key properties (jointly parseable) | Symbol categories (full manifest) | Key properties (jointly parseable) | Symbol categories (full manifest) | Key properties (jointly parseable) | Symbol categories (full manifest) | Key properties (jointly parseable) |
| **CE additions** | 18.35 | **2.05** | 13.02 | **7.22** | **17.33** | 10.93 | 16.91 | **4.83** |
| **RGSP additions** | **18.13** | 2.44 | **11.93** | 8.03 | 17.67 | **10.52** | **16.59** | 5.18 |
| **Addition reduction Δ pp** | +0.22 | -0.39 | +1.09 | -0.81 | -0.33 | +0.41 | +0.33 | -0.35 |
| **CE omissions** | **26.05** | **1.67** | 53.87 | 47.38 | 27.44 | **9.74** | 32.84 | 13.85 |
| **RGSP omissions** | 26.11 | 1.72 | **52.11** | **44.40** | 27.44 | 11.79 | **32.46** | **13.54** |
| **Omission increase Δ pp** | +0.06 | +0.05 | -1.76 | -2.97 | +0.00 | +2.05 | -0.38 | -0.31 |
| **Datasets K** | 10 | 10 | 4 | 4 | 3 | 3 | 17 | 17 |

Addition reduction=CE−RGSP, where positive values indicate improvement; omission increase=RGSP−CE, where positive values indicate deterioration. String-level denominators are full scoring counts. Key-property diagnostics use only paired samples with a parseable reference and two parseable predictions, with the common-subset count as the denominator. Absolute levels in the two rows are not directly comparable. Full-manifest invalid-prediction macro-averages are 4.03% for CE and 4.25% for RGSP on general sets, 10.57% and 11.26% on specialized sets, and 25.56% and 21.89% on long-sequence sets. Bold marks lower error fractions only within the same protocol.

Across four specialized datasets, the fraction of samples with at least one string-level overgeneration falls from 13.02% to 11.93%, a reduction of 1.09 percentage points. The fraction with at least one omission falls from 53.87% to 52.11%, a reduction of 1.76 points. General datasets show slightly lower overgeneration but slightly higher omission, and long-sequence sets do not improve in both measures. Equivalent structures may use different raw-string notation, so these results describe category presence and cannot independently establish correct molecular topology or stereochemistry. Per-symbol FPR/FNR and normalization-sensitivity results appear in Appendix B.2.

In the jointly parseable specialized subset, key-property omission decreases by 2.97 percentage points, but additions increase by 0.81 points. When invalid predictions are included as recovery failures among property-positive references, nuclide-composition failure rises from 53.22% to 57.09% and metal-composition failure from 51.13% to 51.54%, whereas Cyclen-type skeleton failure falls from 89.63% to 82.59%. Higher specialized Exact rates therefore do not imply improvement in every key property. Chelation-related statistics represent only skeletons or connection motifs in the frozen query library, not all chelators. Some groups are small and do not support claims of stability or significance.

# Appendix C Exploratory Mixed-Data Ratio Tests

We use existing short-run tests of the CE branch to examine radiochemical sampling ratios. Evaluation includes 200 samples each from ACS, CLEF, JPO, USPTO, and UOB, together with original Radiochemical95 and Chelator100. General, specialized, and overall scores are equal-weight averages of accuracy on five, two, and seven datasets, respectively. These short-run tests examine changes in data ratios and are not combined with the full 17-set results. Table 67 summarizes these exploratory comparisons.

**Table 67. Existing Group C short-test results for CE at different radiochemical sampling ratios (%)**

| Radiochemical sampling ratio | 0% | 25% | 75% |
| --- | --- | --- | --- |
| **General macro (5)** | 43.80% | **43.90%** | 37.80% |
| **Specialized macro (2)** | **21.47%** | 20.97% | 15.32% |
| **Overall macro (7)** | **37.42%** | 37.35% | 31.38% |

# Appendix D SUMMARY OF MODEL TRAINING HYPERPARAMETERS

Table 68 lists the training hyperparameters.

**Table 68. Model training hyperparameters**

| Parameter | Setting |
| --- | --- |
| Foundation model | Qwen3-VL-4B-Instruct |
| Fine-tuning method | LoRA; $r=64$, $\alpha=128$, dropout=0.05 |
| Trainable modules | Language-model self-attention q_proj, k_proj, v_proj, o_proj; no bias training |
| Frozen modules | Visual encoder, cross-modal projection, and original language-model weights |
| Optimizer | AdamW; $\beta_1=0.9$, $\beta_2=0.999$, $\varepsilon=10^{-8}$ |
| Learning rate | Final-model training: $1\times10^{-5}$; CE/RGSP comparisons: $5\times10^{-5}$ |

| Parameter | Setting |
| --- | --- |
| Schedule and warmup | Cosine schedule; warmup ratio 0.03 for final-model training and 0 for CE/RGSP comparisons |
| Weight decay / gradient clipping | 0/1.0 |
| Per-device batch / GPU processes | 1/2 |
| Gradient accumulation / effective batch | Final-model training: 8/16; CE/RGSP comparisons: 4/8 |
| Precision / gradient checkpointing | BF16 / enabled |
| Image pixel range | 784–262144 |
| Maximum sequence length | model_max_length=384 |
| Random seed | 42 |
| PEFT version recorded in the adapter | 0.18.1 |

# Appendix E Low Frequency Radioactive Nuclide Labels

Tables 69 and 70 list the 100 low-frequency radioactive nuclide labels and 57 low-frequency radiometal nuclide labels, respectively. Counts describe explicit nuclide labels in the final-stage library of 3,011,875 image–SMILES records. Each nuclide is counted once per record. Records containing multiple nuclides can contribute to multiple entries.

**Table 69. Low-frequency radioactive isotope labels**

| Nuclide | Count | Nuclide | Count | Nuclide | Count |
| --- | --- | --- | --- | --- | --- |
| $^{99}Tc$ | 153 | $^{235}U$ | 2 | $^{207}At$ | 1 |
| $^{32}P$ | 143 | $^{238}Pu$ | 2 | $^{210}Bi$ | 1 |
| $^{35}S$ | 138 | $^{241}Am$ | 2 | $^{212}Pb$ | 1 |
| $^{68}Ga$ | 33 | $^{4}H$ | 2 | $^{213}Bi$ | 1 |
| $^{77}Br$ | 25 | $^{59}Fe$ | 2 | $^{223}Ra$ | 1 |
| $^{111}In$ | 23 | $^{72}As$ | 2 | $^{226}Rn$ | 1 |
| $^{75}Se$ | 20 | $^{8}B$ | 2 | $^{227}Ac$ | 1 |
| $^{15}O$ | 17 | $^{98}Tc$ | 2 | $^{229}Th$ | 1 |
| $^{33}P$ | 11 | $^{100}Tc$ | 1 | $^{22}N$ | 1 |
| $^{13}N$ | 10 | $^{101}Pd$ | 1 | $^{230}Pa$ | 1 |
| $^{153}Gd$ | 9 | $^{101}Tc$ | 1 | $^{230}Ra$ | 1 |
| $^{64}Cu$ | 8 | $^{102}Rh$ | 1 | $^{234}Pu$ | 1 |
| $^{67}Cu$ | 8 | $^{103}Ru$ | 1 | $^{238}U$ | 1 |
| $^{8}C$ | 7 | $^{121}I$ | 1 | $^{246}Cf$ | 1 |
| $^{153}Sm$ | 5 | $^{121}Sn$ | 1 | $^{34}Cl$ | 1 |
| $^{67}Ga$ | 5 | $^{122}I$ | 1 | $^{36}Cl$ | 1 |
| $^{197}Hg$ | 4 | $^{125}Sn$ | 1 | $^{44}K$ | 1 |
| $^{201}Tl$ | 4 | $^{132}La$ | 1 | $^{57}Co$ | 1 |
| $^{203}Hg$ | 4 | $^{134}Te$ | 1 | $^{70}Se$ | 1 |
| $^{51}Cr$ | 4 | $^{139}Pr$ | 1 | $^{75}Br$ | 1 |
| $^{90}Y$ | 4 | $^{140}Ba$ | 1 | $^{76}As$ | 1 |
| $^{9}C$ | 4 | $^{147}Tb$ | 1 | $^{77}As$ | 1 |
| $^{15}C$ | 3 | $^{153}Tb$ | 1 | $^{7}B$ | 1 |
| $^{16}C$ | 3 | $^{156}Sm$ | 1 | $^{82}Rb$ | 1 |
| $^{239}Pu$ | 3 | $^{157}Lu$ | 1 | $^{88}Nb$ | 1 |
| $^{80}Br$ | 3 | $^{159}Dy$ | 1 | $^{88}Rb$ | 1 |
| $^{106}Ru$ | 2 | $^{165}Dy$ | 1 | $^{89}Rb$ | 1 |
| $^{12}B$ | 2 | $^{173}Ta$ | 1 | $^{89}Zr$ | 1 |
| $^{177}Lu$ | 2 | $^{179}Ta$ | 1 | $^{90}Sr$ | 1 |
| $^{17}C$ | 2 | $^{17}B$ | 1 | $^{93}Y$ | 1 |
| $^{188}Re$ | 2 | $^{181}Os$ | 1 | $^{94}Ru$ | 1 |
| $^{193}Pt$ | 2 | $^{18}C$ | 1 | $^{9}B$ | 1 |
| $^{198}Au$ | 2 | $^{203}Bi$ | 1 | | |
| $^{225}Ac$ | 2 | $^{205}Pb$ | 1 | | |

Total: 100 nuclides; 741 record–nuclide incidences.

**Table 70. Low-frequency radiometal isotope labels**

| Nuclide | Count | Nuclide | Count | Nuclide | Count |
| --- | --- | --- | --- | --- | --- |
| $^{203}Hg$ | 4 | $^{103}Ru$ | 1 | $^{213}Bi$ | 1 |
| $^{51}Cr$ | 4 | $^{121}Sn$ | 1 | $^{223}Ra$ | 1 |
| $^{90}Y$ | 4 | $^{125}Sn$ | 1 | $^{227}Ac$ | 1 |
| $^{239}Pu$ | 3 | $^{132}La$ | 1 | $^{229}Th$ | 1 |
| $^{106}Ru$ | 2 | $^{139}Pr$ | 1 | $^{230}Pa$ | 1 |
| $^{177}Lu$ | 2 | $^{140}Ba$ | 1 | $^{230}Ra$ | 1 |
| $^{188}Re$ | 2 | $^{147}Tb$ | 1 | $^{234}Pu$ | 1 |
| $^{193}Pt$ | 2 | $^{153}Tb$ | 1 | $^{238}U$ | 1 |
| $^{198}Au$ | 2 | $^{156}Sm$ | 1 | $^{246}Cf$ | 1 |
| $^{225}Ac$ | 2 | $^{157}Lu$ | 1 | $^{44}K$ | 1 |
| $^{235}U$ | 2 | $^{159}Dy$ | 1 | $^{57}Co$ | 1 |
| $^{238}Pu$ | 2 | $^{165}Dy$ | 1 | $^{82}Rb$ | 1 |
| $^{241}Am$ | 2 | $^{173}Ta$ | 1 | $^{88}Nb$ | 1 |
| $^{59}Fe$ | 2 | $^{179}Ta$ | 1 | $^{88}Rb$ | 1 |
| $^{98}Tc$ | 2 | $^{181}Os$ | 1 | $^{89}Rb$ | 1 |
| $^{100}Tc$ | 1 | $^{203}Bi$ | 1 | $^{89}Zr$ | 1 |
| $^{101}Pd$ | 1 | $^{205}Pb$ | 1 | $^{90}Sr$ | 1 |
| $^{101}Tc$ | 1 | $^{210}Bi$ | 1 | $^{93}Y$ | 1 |
| $^{102}Rh$ | 1 | $^{212}Pb$ | 1 | $^{94}Ru$ | 1 |

Total: 57 nuclides; 79 record–nuclide incidences.

Radiometal labels are a subset of the radioactive-isotope inventory. Classification follows NUBASE2020 [27]. Counts use stored reference SMILES without additional chemical-validity filtering or molecule-level deduplication. Unresolved isotope labels are excluded.